\documentclass{article}
\ifdefined\pdftrailerid\pdftrailerid{}\fi
\usepackage[T1]{fontenc}
\usepackage{microtype,graphicx,booktabs,hyperref}
\usepackage[preprint]{icml2027}
\usepackage{amsmath,amssymb,amsthm}
\newtheorem{thm}{Theorem}
\newtheorem{cor}{Corollary}
\newtheorem{prop}{Proposition}
\newtheorem{lemma}{Lemma}

\newcommand{\T}{\mathcal T}

\newcommand{\hd}[1]{\par\noindent\textbf{#1}\enspace}
\newcommand{\EE}{\mathbb E}

\newcommand{\ind}{\mathbf 1}
\definecolor{query}{HTML}{00655E}
\definecolor{unread}{HTML}{D5DFE3}
\icmltitlerunning{Randomization and Forecasts in Exact Model Comparison}
\newcommand{\score}{\mathrm F}
\hypersetup{pdfsubject={Hidden job times in exact fixed-order comparisons}}
\begin{document}
\urlstyle{same}
\twocolumn[
\icmltitle{When Can Randomization and Time Forecasts Help\texorpdfstring{\\}{ }Exact Model Comparison?}
\begin{icmlauthorlist}
\icmlauthor{Haojun Weng}{}
\quad \icmlauthor{Zijie Chen}{}
\quad \icmlauthor{Qing Yang}{}
\quad \icmlauthor{Qian Yu}{}
\quad \icmlauthor{Yuefu Zhou}{}
\quad \icmlauthor{Zhouting Mo}{}
\\
\icmlauthor{Xuenan Wang}{}
\quad \icmlauthor{Chuan Wu}{}
\quad \icmlauthor{Jin Xia}{}
\quad \icmlauthor{Haobin Pan}{}
\quad \icmlauthor{Hao Fu}{}
\end{icmlauthorlist}
\icmlkeywords{model evaluation, online scheduling, macro-F1, Matthews correlation, duration forecasts, adaptive batching, decision certificates, query complexity}
\vskip 0.3in
]
\makeatletter
\global\icml@noticeprintedtrue
{\let\thefootnote\relax\let\@footnotetext\H@@footnotetext\footnotetext{\hspace*{-\footnotesep}\Notice@String}}
\makeatother
\begin{abstract}
Two classifiers have predicted every row of a test set. We buy labels in order until all completions give the same strict winner or we reach the end. Each batch waits for its slowest reply. With up to three parallel jobs of unbounded hidden duration, when can randomization beat twice the best legal service time in hindsight? Count consecutive repetitions of the change from two safe purchases to three. A uniform improvement is possible exactly when these runs have bounded length. The sharp worst-case ratio is $13/7$ for binary Matthews correlation (MCC) and two for binary macro-F1. For MCC, perfect duration forecasts cannot improve this ratio at optimal robustness to forecast errors. Any positive slack permits improvement. A threshold policy guarantees $7/4$ with exact forecasts for every stopping rule. In 13 archived comparisons, greedy batching reduced 1,747 sequential macro-F1 requests to 591 at the same label cost. Stronger time guarantees did not reliably shorten service.
\end{abstract}

\section{Introduction}
Suppose two classifiers predict which passages a reader will find relevant. One more judgment might settle the ranking. Ordering a second judgment at the same time then risks paying for a label we never needed. If no single reply could settle it, waiting wastes a round.

In a replay of FiRA relevance judgments \citep{fira2020}, at most two purchases were safe after 182 replies. One reply later, three were safe. A fixed grid can split that legal triple into three requests (Figure~\ref{fig:grid}). If those three jobs take much longer than the rest, the split dominates the cost.

\citet{wengrounds} minimized rounds for a fixed order with a bound on excess labels. We use their zero-excess rule, so every policy stops at the first decisive prefix. We study service time. The round-optimal policy costs at most twice the best legal time in hindsight. Can randomization or forecasts improve that guarantee?

\begin{table}[t]
\caption{Optimal worst-case time ratios for binary comparisons. The order is supplied. Each request buys at most three labels with at least three workers and no excess. Width counts include zero if it occurs. Each row takes a supremum over the indicated class of tables.}
\label{tab:values}
\centering
\begin{tabular*}{\columnwidth}{@{\extracolsep{\fill}}lcc@{}}
\toprule
Score & Deterministic & Randomized\\
\midrule
Macro-F1 & 2 & 2\\
MCC, up to four widths & 2 & $13/7$\\
MCC, up to three & 2 & $20/11$\\
MCC, up to two & 2 & $23/13$\\
MCC, one & 2 & $5/3$\\
\bottomrule
\end{tabular*}
\end{table}

\hd{What changes the answer?}
With up to three jobs per batch, a single $2\to3$ transition defeats a randomly shifted grid. To defeat \emph{every} randomized policy, a class must allow arbitrarily long uninterrupted runs of such transitions. A probability flow on answer prefixes handles feedback about past job times. For runs of length at most $k$ we obtain the sharp bound $2-1/(2k+3)$ over binary stopping rules.

This criterion separates the two scores in Table~\ref{tab:values}. For the binary Matthews correlation coefficient (MCC), the comparison reduces to the sign of a sum. Each transition forces a strict decrease among known row weights. Additional constraints between answer paths give the sharp ratios in the table. Binary macro-F1 allows unbounded runs. The two scores have different class optima only at cap three.

\hd{What can forecasts buy?}
Even with correct duration estimates, the scheduler still lacks the answers. For MCC we separate that uncertainty from the cost of protecting against prediction errors. Requiring the optimal $13/7$ guarantee leaves no room for improvement under exact forecasts. Allowing any positive slack makes improvement possible. We test the resulting threshold rule on archived timings, where worst-case gains can come at a cost.

\hd{Prior work.}
Active testing and model selection allocate labels to estimate performance or choose a model \citep{kossen,okanovic}. \citet{kuboyama} gives certificate budgets and exact stopping for selective risk rankings. \citet{f1} bound positive-class F1 rankings after disagreement labeling. These choices determine how many labels to buy. We optimize waiting time under the resulting constraints.

Batch testing already covers score thresholds and known set costs \citep{ghuge,harris,tan}. Parallel queries can optimize rounds \citep{parallel}. Scheduling with unknown execution times can require completing all jobs \citep{uets}. Here each answer can change the next legal endpoint. For a known path the benchmark is a sum-of-max partition \citep{maxpartition} (Appendix~\ref{app:finite}). We use standard flow representations \citep{sequence,occupancy} and shifted boundaries \citep[Appendix C]{lugrid}. The difficulty is to make the same flow control hidden times on incompatible answer paths.

Untrusted advice separates guarantees for correct and arbitrary predictions \citep{untrustedadvice,weizhang}. Optimal robustness can already rule out a consistency gain in two-stage matching \citep{jinma}. Prediction games weight the two guarantees \citep{predictiongames}. Related scheduling work predicts processing times on a single machine \citep{benomarperchet}, future arrivals \citep{lookahead} or a feasible service plan \citep{luadvice}. Here forecasts specify durations only. They reveal neither the final prefix nor a feasible plan for buying it.
\section{What can a request safely buy?}\label{sec:model}
The evaluator knows the predictions of two classifiers $A,B$ on $N$ ordered rows. Every assignment of labels from a finite alphabet is possible. A prefix forces a strict winner when the score difference $g=\score(A)-\score(B)$ has the same nonzero sign on every completion. Let $\tau(y)$ be the first such position on label path $y$, or $N$ if there is none. A possible tie blocks a strict verdict. Our contract requires a full read to report a tie, even if a tie can be inferred earlier. We set aside identical prediction vectors as free ties and assume the empty prefix is unresolved. More generally, any sign function on answer strings defines such a stopping tree.

A request commits to the next one to $b$ labels. It reveals all its answers together. Every policy must finish having purchased exactly $\tau(y)$ labels for every input and every random seed. This restriction fixes the label bill for a given order. An extra purchase that seems harmless on a typical instance could be an expensive last job.

\hd{Legal boundaries.}
For unresolved $h$ of length $i$, let
\begin{align*}
 T(h)&=\min_{y\text{ extending }h}\tau(y),\\
 Q(h)&=\min(i+b,T(h)),\qquad q_i=Q(h)-i.
\end{align*}
On a fixed label path $Q_i$ is determined by its first $i$ answers, independently of batching. It is known at each reached prefix. Here $q_i$ is the maximum permitted length, or permission. Any longer request overshoots capacity or the first verdict on some completion. Any length at most $q_i$ is safe, provided we check for a verdict before continuing. The set of completions shrinks with $i$, so $Q_i$ never decreases. The permissions $q_i$ can go up or down.

The next result specializes Theorem~1 of \citet{wengrounds} to zero excess. We give the argument for a general stopping tree.

\begin{prop}[Longest safe request]\label{prop:greedy}
Buying through $Q_i$ minimizes the number of requests on every path simultaneously.
\end{prop}
\begin{proof}
If greedy has reached at least as far as a competing policy after $r$ rounds, monotonicity of $Q$ preserves this inequality at the next round. Start at zero and hold stopped positions at $\tau$.
\end{proof}

\hd{Hidden service times.}
There are at least $b$ identical workers. Batch $(i,j]$ incurs cost
\[
 C(i,j)=d+\max_{i<k\le j} t_k .
\]
The common delay $0\le d<\infty$ is fixed and known. Job times $t_k>0$ have no upper bound, are hidden until service, and impose no restrictions on labels. The next batch waits for all replies. We ignore computation in this objective. A policy may use every previous time and answer. The adversary fixes the entire input before the policy draws its seed.

The benchmark knows both vectors but must start at zero, end at $\tau$ and obey $j\le Q_i$ at each step. Each such partition can be realized on this path by a safe policy that switches to singletons upon the first unexpected answer. The optimum $T^*$ is the shortest path from $0$ to $\tau$ with these arcs and costs $C(i,j)$. Compare a policy $\pi$ by
\[
 \rho(\pi)=\sup_{y,t}\frac{\mathbb E_\omega T_\pi(y,t;\omega)}{T^*(y,t)} .
\]
For a fixed prediction table and order write $\rho_*$ for the infimum over policies. A metric's guarantee takes the supremum of these optima over all nontrivial tables, sizes and supplied orders. The policy sees the table and order in advance.

\hd{Why two is the deterministic benchmark.}
Every legal segment meets at most two greedy batches. If its first job lies in a greedy batch ending at $k$, its end cannot exceed $Q_k$ when $k<\tau$. Splitting greedy batches at comparator boundaries only increases cost, and each piece costs at most its containing segment. This proves a factor of two, adapting the interval argument of \citet{busy}.

For sharpness at $b=3$, use eight rows with opposite balanced predictions. Both binary metrics considered below compare the numbers of votes for each classifier. Take a path of votes for $A$. The first two length-three windows are legal, and overlap. On the all-unit input a deterministic rule splits at least one. Give just that window duration $M$ per job. The decision that first splits the window is committed before seeing any of its durations. The policy pays at least $2M$, while the benchmark buys that window intact for total cost $M+O(1+d)$. Let $M$ grow.

\section{Reducing hidden times to cut probabilities}\label{sec:cuts}
A cut after job $k$ means the policy places a boundary at $k$. Count the cuts strictly inside a legal comparator segment $I$, even on runs skipping its starting boundary. Write $K(I)$ for the expected count.

\begin{lemma}[A fixed label path]\label{lem:fixed}
For a policy whose choices ignore durations, the supremum of the time ratio over all durations on a given label path equals
\[
                 1+\max_{I\ \mathrm{legal}}K(I).
\]
\end{lemma}
\begin{proof}
Split policy batches at comparator boundaries. Each comparator batch contains one more piece than the number of internal cuts. Each piece costs at most the comparator charge, including delay. Take expectations and sum. For equality, give all jobs in a maximizing segment time $M$ and all others time one. Its cut count is unchanged. Each intersecting policy batch costs at least $M$. A comparator buys the segment intact and uses singletons elsewhere for at most $M+N(1+d)$. Let $M$ tend to infinity.
\end{proof}

A policy using past times could change its cuts when the long jobs move. To handle it, build the finite tree of prefixes stopping at $\tau$. Put $x_h$ units of probability at node $h$, with one unit at the root. Send $e_{h,\ell}$ units to length $\ell$ for $1\le\ell\le q_{|h|}$. The same amount reaches \emph{each} descendant that many levels below. The labels are possible answers, with no probability distribution. Incoming mass sums over possible previous boundaries on the same path. Impose flow conservation and minimize a common upper bound $\eta$ on the sum of $x$ at internal positions of every legal segment on every path. Appendix~\ref{app:causal-flow} gives the linear program.

\begin{thm}[One flow for all durations]\label{th:flow}
For $b=2$ or $3$, the optimal ratio for a fixed table and order is $1+\eta_*$, where $\eta_*$ is the program optimum. It is independent of $d$. A policy ignoring durations attains it.
\end{thm}
\begin{proof}[Key step]
Drawing lengths in proportion to outgoing mass implements the flow, so Lemma~\ref{lem:fixed} gives the upper bound. For the converse, run any policy on the same reference times $t_j=L^j$ on every answer path. This defines a common flow. To test a legal segment starting after $i$, replace every time within it by $L^{i+1}$ and every later time by one. A cut after $k$ is determined before observing job $k$. The two inputs agree through job $i+1$, so they have identical internal cuts at $i+1$ and $i+2$ under coupled seeds. These are all the possible internal cuts. The comparator's other costs are uniformly negligible as $L$ increases. Thus any guarantee must bound every window of that same flow. At cap four a third internal cut could already use a changed time.
\end{proof}

The tree can be exponential. The value of this reduction is that inequalities from incompatible answer paths now constrain a single policy. The bounds below avoid building the tree.
\section{When is a uniform improvement possible?}\label{sec:pattern}
Take $b=3$. An occurrence of $2,3$ means that one more answer has made a larger request safe. We will see why \emph{consecutive} occurrences matter.

\begin{thm}[Alternating permissions]\label{th:alt}
For a finite stopping tree $\T$, let $k(\T)$ be the largest integer $k\ge0$ for which $(2,3)^k$ occurs contiguously on some answer path. Count every prefix, including those skipped by a policy. A class of trees has optimal worst-case ratio strictly below two if and only if $k(\T)$ is uniformly bounded. Over all binary-answer stopping trees with $k(\T)\le k$, the sharp supremum is
\[
                  2-\frac{1}{2k+3}.
\]
\end{thm}

\begin{proof}[Proof outline]
For a run of length $k\ge1$ put $s_r=s_0+2r$ and let $x_r$ be the cut probability at $s_r$, for $0\le r\le k$. For $r<k$ we have $q_{s_r-1}=2,\ q_{s_r}=3$. The pair forces a cut at $s_r$ or $s_r+1$. The triple bounds cuts at $s_r+1,s_r+2$. Hence
\[
 \eta\ge1-x_r+x_{r+1}.
\]
Summing and using $x_0\le\eta$ gives $\eta\ge k/(k+1)$. Unbounded runs force ratio two by Theorem~\ref{th:flow}.

Conversely let $K=2k+3$. Simulate $K$ equally likely seeds. At depth $i$ let $(x,y,z)$ count those headed to positions $i,i+1,i+2$. Sending $r,s,t$ arrivals one, two and three steps gives $(y+r,z+s,t)$. After a triple the next two internal counts must sum to at most $K-1$. Each successive $2,3$ in a run reduces the required reserve for the next pair by one. Appendix~\ref{app:alternation} gives feasible integer moves, so every legal window has at most $K-1$ internal cuts across the seeds.

For sharpness we construct binary trees offering two futures at a triple. One continues with triples, the other starts a run through a pair. Both futures share the probability of cutting after the very next job. Iterating this constraint on finite trees gives the matching limit (Appendix~\ref{app:alt-sharp}).
\end{proof}

For an individual tree with $k=k(\T)$ the proof gives
\[
 2-\frac1{k+1}\le\rho_*\le 2-\frac1{2k+3}.
\]
Thus every finite table admits a ratio below two. Individual scores can impose further restrictions.
\section{What the metric controls}\label{sec:structure}
Can a random grid exploit the run limit? Draw one residue modulo three uniformly. After prefix $i$, take the longest legal batch that ends no later than the next strictly larger grid point with that residue. The grid is fixed throughout the run. Randomly shifted grouping also gives a $5/3$ factor at lifetime three in online hypergraph matching with exact within-group optimization \citep[Theorem 6]{pavone}. Here the scheduler commits before it sees the group answers.

\begin{prop}[When a shifted grid loses its guarantee]\label{prop:grid}
On a fixed label path the shifted grid has worst time ratio
\[
 1+\tfrac13\max_{i<\tau}\big(q_i-1+
 \ind\{i>0,\ q_{i-1}=2,\ q_i\ge2\}\big).
\]
Thus its ratio is two exactly when a permission of two is immediately followed by three. Otherwise it is at most $5/3$.
\end{prop}

\begin{proof}
Consider the longest legal window after $i$. Shorter windows cannot add cuts. The three shifts put one mandatory cut at each internal position in total. Shift $i$ reaches $i$ and covers the window. Shift $i+1$ cannot cut again inside it since $Q_{i+1}\ge Q_i$. For shift $i+2$, either $i=0$ or it reaches the mandatory point $i-1$. From there a permission of three reaches $i+2$, and a permission of one reaches $i$ where the rule can cover the first two jobs if needed. Only a permission of two places an extra cut at $i+1$. It is internal if $q_i\ge2$. Apply Lemma~\ref{lem:fixed}.
\end{proof}

\hd{An additive sign.}
Suppose $\operatorname{sgn} g(y)=\operatorname{sgn}\sum_j w_j(y_j)$ with known functions $w_j$. Let $W_j$ be the range (maximum minus minimum) of row $j$. Write $[L_i,U_i]$ for the interval between the minimum and maximum totals after $i$ answers. Define
\[
          D_i=\min(-L_i,U_i)
\]
while unresolved. This distance to the nearer strict verdict is nonnegative and nonincreasing. By choosing the next $k$ answers favorably, the largest possible new minimum is $L_i+\sum_{j=i+1}^{i+k}W_j$. The smallest possible new maximum is $U_i$ minus the same sum. Thus a strict verdict is attainable by then exactly when the sum exceeds $D_i$. A tie at equality still blocks it. Take the earliest such $k$, defaulting to the remaining length, then cap at three.

\begin{lemma}[Width restriction]\label{lem:descent}
For an additive sign, if $i<j$, $q_i=2$ and $q_j=3$, then
\[
 W_{i+1}+W_{i+2}>D_i\ge D_j\ge W_{j+1}+W_{j+2}.
\]
\end{lemma}
\begin{proof}
The earlier pair cannot be caused by the end of the table, since a later triple is possible. Apply the strict test twice.
\end{proof}

Consequently $q_i=2,\ q_{i+1}=3$ requires $W_{i+1}>W_{i+3}$. With $m$ distinct widths, consecutive transitions force a descent of length at most $m-1$. Theorem~\ref{th:alt} already gives $2-1/(2m+1)$. If each width is at most the one two places later, the grid guarantees $5/3$ for \emph{every} labeling. Sorting by increasing width enforces the condition. This changes the underlying order and can increase $\tau$ substantially.

\hd{Sharpness for this order restriction.}
With eight opposite balanced predictions, every row has the same MCC width. The first three triples are legal along an all-$A$ voting path. They overlap at job three, so at most one is intact per seed. The sum of expected internal cuts over them is at least two. By Theorem~\ref{th:flow} the ratio is at least $5/3$. In fact this lower bound holds even if we choose the order from predictions. The balanced example works in every permutation. Thus if the evaluator chooses a deterministic order from predictions before the adversary fixes labels and durations, the binary MCC value is $5/3$ relative to hindsight on that order. We make no claim about a hidden random order.

\hd{Why binary MCC qualifies.}
For $A$, let $P$ count predicted zeros, $R$ true zeros and $a$ joint zeros. The binary Matthews correlation coefficient is \citep{gorodkin,mccformula}
\[
 \frac{Na-PR}{\sqrt{P(N-P)R(N-R)}},
\]
defined as zero at singularities. Write $P'$ for the count for $B$. Set
\begin{align*}
 w_j(0)&=\frac{N\ind\{A_j=0\}-P}{\sqrt{P(N-P)}}\\
       &\quad-\frac{N\ind\{B_j=0\}-P'}{\sqrt{P'(N-P')}},\\
 w_j(1)&=-w_j(0),
\end{align*}
omitting a term for a constant classifier. The sum has the required sign. For nonconstant truth it is the gap times $2\sqrt{R(N-R)}$. At constant truth both sums vanish. There are at most four widths, one per prediction pair. Exact comparisons use signs followed by squared magnitudes. After a linear scan, each test takes a constant number of operations on $O(\log(N+2))$-bit integers.

\hd{Why the same restriction need not hold for macro-F1.}
We average the classwise F1 scores \citep{opitz}, defining $0/0=0$. With the above counts the score of $A$ is
\[
       \frac{a}{P+R}+\frac{N-P-R+a}{2N-P-R}.
\]
Changing one shared label changes both denominators. As shown below, the same prediction types can keep producing alternating permissions indefinitely. Appendix~\ref{app:guards} gives the exact test used in the replay.
\section{Sharp ratios for a supplied order}\label{sec:sharp}

\begin{thm}[The metric changes the value of randomization]\label{thm:sharp}
For binary classification with batch cap three, at least three workers and zero excess, the optimal worst-case expected time ratio is $2$ for macro-F1 and $13/7$ for MCC. Both deterministic optima are $2$. For MCC with at most one, two or three distinct widths, the respective values are $5/3$, $23/13$ and $20/11$.
\end{thm}

The ratios take separate suprema over all nontrivial tables and orders. Theorem~\ref{th:alt} implies that no finite table attains two under optimal randomization.

\subsection{Macro-F1 can force arbitrarily long runs}
For any $k\ge1$ we realize $k$ consecutive $2,3$ transitions on $6k+12$ rows. By Theorem~\ref{th:alt}, this proves the class value two.

\hd{How to realize the path.}
Start with $k+1$ rows of type $00$ with label one and $2k+3$ of type $10$ with label zero. Then place $k+1$ pairs alternating between $(11,10)$ and $(10,11)$. The labels on $11$ and $10$ in this part are zero and one respectively. Add $k+6$ further $10$ rows with label one. Let $s_r$ be the first job of pair $r$, starting at $r=0$. For $0\le r<k$ we have $q_{s_r-1}=2$ and $q_{s_r}=3$. Before the pair, favorable answers on one job of each type could force $B$. After the first actual answer the next two jobs have identical types. Even the best such pair falls short or ties, and the third job restores the possibility of a strict win. Appendix~\ref{app:stairs} gives the arithmetic and excludes a competing win for $A$.

\subsection{MCC permits a seven-seed policy}
To guarantee $13/7$ it suffices to distribute seven equally likely seeds so there are at most six internal cuts, counted with multiplicity, in every legal window. A shift of a fixed grid cannot always do this. Instead we track which future triples are still possible.

Rank the widths increasingly from one to at most four. Track a set $H$, initially all ten sorted pairs of ranks. When $q_i=2$, remove the next rank pair and all pairs at least as large in both coordinates. Lemma~\ref{lem:descent} ensures that a future triple must begin with a surviving pair. The set shrinks during a run and has just sixteen possible values.

Use the counts $(x,y,z)$ of Section~\ref{sec:pattern}. A backward pass over predictions stores four thresholds $a,F,G,J$ for each depth and $H$. After a singleton all seeds arrive. After a pair, $z=0$ and $a\le x\le6$. After a triple,
\[
 x,z\ge1,\quad (x,y,z)\le (7-F,7-G,7-J).
\]
In this last state enforce $x+x'\le6$ on the next update. This counts both internal cuts, even when made by the same seed.

\hd{Why seven suffice.}
Let $u$ be the first upcoming rank and $a_2$ the next threshold after a pair. The key bounds are
\[
 a_2\le u,\quad 2\le F,G,J\le5,\quad F+G+J\le14 .
\]
Equality $F=5$ requires the third upcoming rank to be below four. Equality $J=5$ requires it to equal four. Their incompatibility ensures enough total capacity. Appendix~\ref{app:analytic-seven} proves the recursion and feasible integer moves. The rule takes $O(N)$ word operations and space.

\subsection{Two paths force all six cuts}\label{sec:coupling}
Use $X=00,D=01,Y=10,Z=11$. Take the following ordered predictions and two possible label paths:
\[
\begin{array}{rl}
 \text{pairs}&\mathtt{ZZYYYDDYYXXZZZY}\\
 \mathcal A&\mathtt{111111110010010}\\
 \mathcal B&\mathtt{111100110010110}.
\end{array}
\]
Both have $\tau=15$. Here are the relevant permissions:
\[
\begin{array}{c|rrrrrrrrrr}
 i &4&5&6&7&8&9&10&11&12&13\\\hline
 q_i(\mathcal A)&3&2&3&2&3&2&3&2&2&2\\
 q_i(\mathcal B)&3&3&2&3&2&3&2&3&2&2
\end{array}
\]
The predicted zero counts are 4 and 8. Substitution in the width test gives the table, also verified from all $2^{15}$ complete labelings.

For any feasible flow let $a_j,b_j$ be the probabilities of a boundary after job $j$ on the respective paths. Couple the two implementations by seed. They share the first four answers, so the batch containing job five is identical. Hence $a_5=b_5=x$. Unless that batch ends at five, it also decides whether there is a cut after six. Thus $a_6\le x+b_6$.

On $\mathcal A$ take the five inclusive windows
\[
 [5,7],\ [7,9],\ [9,11],\ [11,13],\ [13,14].
\]
On $\mathcal B$ shift each one place right. All are legal. The first on $\mathcal A$ has $x+a_6$ expected cuts. The other four have at least $4-a_6$ in total, since for $j=6,8,10,12$ a cut after $j$ or $j+1$ is mandatory. The five on $\mathcal B$ give at least $4+b_6$ by the shifted constraints. Count the last four on $\mathcal A$ twice and every other window once:
\[
 14\eta\ge x+a_6+2(4-a_6)+4+b_6\ge12.
\]
Thus $\eta\ge6/7$. By Theorem~\ref{th:flow} this holds even when a policy exploits past durations. Every optimal flow must saturate all ten of these constraints. 

\hd{Fewer widths.}
Appendices~\ref{app:three-width} and~\ref{app:two-width} give the remaining bounds. For three widths, eleven seeds allow nine internal cuts per window. For two, thirteen seeds allow ten. Matching lower bounds couple two or four paths respectively. The upper bounds apply to arbitrary additive signs with the same number of widths. Binary MCC supplies the lower examples.
\subsection{Is three an arbitrary cap?}
It is the only cap that separates these two metrics in the fully parallel model. With at least as many workers as jobs per batch and a supplied order, the unrestricted binary values are
\[
\begin{array}{c|cccc}
 b&1&2&3&\ge4\\ \hline
 \text{macro-F1}&1&3/2&2&2\\
 \text{MCC}&1&3/2&13/7&2 .
\end{array}
\]
At cap two, alternating boundary positions protects a legal pair with probability at least one half. At cap three, a restriction to two followed by permission for three forces a descent in widths for MCC. At a larger cap, the cap itself can impose one restriction and the score the next. We construct cycles that alternate these two causes even with nonconstant binary predictions. The direct lower bound in Appendix~\ref{app:large} allows adaptation to all previous durations. It does not extend the flow characterization beyond cap three.
\section{What if all durations are predicted?}\label{sec:advice}

Suppose the policy sees a forecast $\hat t\in(0,\infty)^N$ of durations before choosing its first batch. Past replies and times remain available. Every positive $t$ is possible for every $\hat t$. The adversary fixes $(\hat t,y,t)$ before the seed. Define robustness and consistency by
\[
 R=\sup_{\hat t,y,t}\frac{\EE T_{\pi}(\hat t,y,t)}{T^*(y,t)},\quad
 C=\sup_{y,t}\frac{\EE T_{\pi}(t,y,t)}{T^*(y,t)} .
\]
In $C$ the forecast happens to be exact. The policy has no assurance of accuracy.

\begin{cor}[Exact forecasts at optimal robustness]\label{th:advice}
Fix a table and order as in Theorem~\ref{th:flow}, at cap two or three. If $R$ equals the optimal ratio $\rho_*$ without forecasts, then $C=\rho_*$. For binary MCC at cap three, the worst-case ratios over all tables and orders satisfy
\[
                         C+6R\ge13 .
\]
Hence $R=13/7$ forces $C=13/7$ for the class.
\end{cor}

\begin{proof}
By finite minimax, some distribution over legal windows on answer paths forces a mean payoff of at least $\rho_*$ against every flow. The payoff is one plus the expected internal cuts.

Fix one window of positive mass $a$. Give the policy the \emph{same} forecast on every test, namely the long-job test for this window in Theorem~\ref{th:flow}. For each scale $L$, freezing the forecast gives an ordinary policy with feedback. The coupling preserves the internal cuts of each tested window from one common reference flow. Hence the payoff on the chosen window is at most $(1+o(1))C$, and on every other window at most $(1+o(1))R$. Averaging and taking $L$ to infinity gives
\[
                 aC+(1-a)R\ge\rho_* .
\]
Since $C\le R$, equality at optimal robustness follows. In Section~\ref{sec:coupling} the ten windows with total weight fourteen force mean payoff $13/7$. Choose $[7,9]$ on $\mathcal A$, of weight two. This gives the displayed MCC bound.
\end{proof}

The weighting follows \citet[preprint, Lemma 6 and Section 4]{predictiongames}. Theorem~\ref{th:flow} links each window to a test with feedback. Appendix~\ref{app:advice} gives the width-specific bounds. At cap three the macro-F1 class endpoint remains open.

\begin{thm}[A threshold for predicted durations]\label{th:growth}
At cap three, one policy achieves $C\le7/4$ for every stopping rule, given the order and common delay. Every legal policy satisfies $R\le3$.
\end{thm}
\begin{proof}[Policy and proof outline]
Draw $U$ uniformly on $(0,1)$ and set $A=\min(e/4,1/(4U))$ once. Add the delay to each forecast. Start with the next job and scan through $Q_i=\min(i+3,T(h))$. Stop before the first subsequent forecast exceeding the running maximum divided by $A$.

Charge each job the increment it causes in the actual batch maximum, including delay. At most three charges fall in each hindsight segment, giving $R\le3$. For correct forecasts, the hard case is a batch entering a hindsight triple from the left. Its existing maximum already pays part of the first job. A subsequent split requires a large predicted increase. Appendix~\ref{app:growth} bounds the expected excess charge by $3/4$ of the segment cost.
\end{proof}

\hd{Any positive slack helps MCC.}
Let $C^*(r)=\inf_{\pi:R(\pi)\le r}C(\pi)$ for binary MCC or for the fifteen-row table alone. Set $r_0=13/7$. For $r_0\le r\le3$,
\[
 \max\{13-6r,(1+\sqrt2)/2\}
 \le C^*(r)\le r_0-\tfrac{3}{32}(r-r_0).
\]
For the upper bound use the threshold with probability $(r-r_0)/(3-r_0)$ and the seven-seed policy otherwise. For $r\ge3$ use the threshold alone. The lower bound combines Corollary~\ref{th:advice} and two paths with identical exact forecasts but different best batches (Appendix~\ref{app:fifteen}). Thus $C^*(r_0)=r_0$ and $C^*(r)<r_0$ for every $r>r_0$. The frontier between the bounds is open.

Mixing also improves on the respective tight endpoints for the classes with at most two or three widths, since $23/13,20/11>7/4$ (Appendix~\ref{app:advice}).

\begin{prop}[What the window tests miss]\label{prop:four}
Take two copies each of $01$ and $10$, in any order, at cap three. For both metrics the minimum robustness is $3/2$. At any budget \mbox{$r\ge3/2$},
\[
 \min_{\pi:\,R(\pi)\le r} C(\pi)
    =1+\max\{2-r,(\sqrt{2}-1)/2\}.
\]
Weighting the preceding tests in every way, with one designated forecast interval, gives only $1+\max\{2-r,0\}$ as a lower bound.
\end{prop}

The gap comes from two answer paths with identical, correctly predicted times but different best first batches (Appendix~\ref{app:advice}). The full MCC class tradeoff remains open.

\hd{Keeping the original guarantee.}
Where triples remain legal, reroute the seven seeds to minimize predicted service over the 36 count triples $(x,y,z)$ per layer. Preserve endpoint states and cut budgets. The original routing stays feasible, so exact predictions at $d=0$ guarantee expected time no higher than this reference.

Repeat $01,10$ six times with all votes for $A$. Jobs three and four take three units, the rest one. Both policies buy seven labels. Mean service falls from $45/7$ to $41/7$, while requests rise from $21/7$ to $25/7$. Unit delay erases the saving. Appendix~\ref{app:forecastpolicy} also treats regrouping mandatory jobs against the original benchmark.
\section{How many extra requests are unavoidable?}\label{sec:roundcost}
A shorter service time can cost more round trips. To see why, fix any actual durations and a legal window. If a policy guarantees $2-\delta$ for all durations, the window lies in one batch with probability at least $\delta$. Making all its jobs arbitrarily slow preserves the decision that first splits it. A split costs at least twice the dominant job time.

\begin{prop}[Request price]\label{prop:price}
For each $k\ge1$, a binary MCC table of $27k$ rows with only two widths has a path on which greedy takes $9k$ requests. On that path, any policy guaranteeing $2-\delta$, $0\le\delta\le1/3$, takes at least
\[
                      9k+(2k+1)\delta
\]
requests in expectation on \emph{every} duration vector.
\end{prop}

The construction forces extra cuts around $2k$ disjoint pairs of consecutive restrictions. At $13/7$ the relative penalty exceeds $2/63$. Appendix~\ref{pathprice:app} gives the proof and a linear-time calculation of a lower bound for any path. The bound is attainable when the permission sequence is announced in advance. A policy facing unknown answers must reconcile several paths at once.
\begin{table*}[t]
\caption{Expected seconds to compare by MCC with zero delay. Each duration is taken from the same trial as its label. Best is the fastest legal partition after seeing the path and times. Width uses $2m+1$ seeds. Seven is the frozen policy. Analytic is the constructive policy proved in Appendix~\ref{app:analytic-seven}. Times are stored to the nearest microsecond.}
\label{tab:timed}
\centering
\begin{tabular}{lrrrrrrr}
\toprule
Panel & $m$ & Best & Greedy & Grid & Width & Seven & Analytic\\
\midrule
Chess & 4 & 1,001.85 & 1,086.43 & 1,075.04 & 1,287.57 & 1,082.01 & 1,080.37\\
Lexical & 2 & 278.06 & 283.52 & 286.98 & 323.78 & 286.66 & 285.00\\
PISA & 3 & 29,800.51 & 32,081.42 & 31,668.63 & 36,290.92 & 31,723.08 & 31,838.02\\
\midrule
FiRA (exploratory)&3&3,818.78&4,064.96&4,193.65&4,700.60&4,142.31&4,136.22\\
\bottomrule
\end{tabular}
\end{table*}
\section{How much does protection cost?}\label{sec:study}
\hd{Original study.}
We fixed the comparison before replaying nine sources. Four UCI tests compare logistic regression with a random forest. In five studies we predicted individual human errors with categorical naive Bayes and a depth-two tree. Two gave identical predictions. We added FiRA for exploration. The main replay uses three workers, batches of at most three and zero delay. We place disagreements first, breaking ties by hash. Table~\ref{tab:timed} averages all seeds, keeping answers paired with their times. Seven is a frozen seven-seed policy and Analytic is the later constructive rule (Appendix~\ref{app:policies}).

\hd{What saves labels?}
On Shoppers the 23 disagreements settled macro-F1. MCC needed another 523 labels for the same winner. On Lexical and PISA even the winner changed (Table~\ref{tab:labels}).

Across the seven nontrivial primary panels and six additional panels below, exact macro-F1 decisions took 1,747 of 7,476 labels in a post hoc replay (Table~\ref{tab:paid}). Minimizing each class gap separately can charge the same row to incompatible outcomes. That conservative test took 1,796 labels. Forcing the two classes to agree on the unknown positive count reduced this to 1,767. Exact sequential testing and greedy batching both bought 1,747 labels, in 1,747 and 591 requests respectively.

\hd{How does the order affect this gap?}
On a constructed family with six disagreements, read those six first. The joint test stops at the second row where both predict zero. The separate test waits for the third. The gap is exactly the distance between those rows. On 614 rows it can reach 315 labels, yet averages only 2.06 under a uniform shuffle of the agreements. As the family grows, the maximum grows linearly and the mean tends to two (Proposition~\ref{prop:occurrence}).

\hd{Measured durations (Table~\ref{tab:timed}).}
Against the simple width rule, Seven used fewer requests on all seven nontrivial primary tests (median $22.05\%$ fewer). It took $11.46$--$15.97\%$ less time on the three primary timed panels. Greedy was much harder to improve on. Seven used more requests on all seven and changed time by $-0.41\%$, $+1.11\%$ and $-1.12\%$ on Chess, Lexical and PISA. The grid beat Seven twice. A delay of one panel median per request changed the median against greedy from $-0.41\%$ to $+0.46\%$.

\hd{Which guarantee holds on the recorded paths?}
By Lemma~\ref{lem:fixed}, the grid reached $5/3$ and Seven reached $13/7$ in the worst case over durations on all seven main paths. Three overlapping legal triples made $5/3$ optimal for a duration-independent policy on each path. On the same predictions and orders we found alternative labels giving a $2\to3$ transition and a grid ratio of two on every table. Increasing width protected the grid for all labels but raised $\tau_M$ on all seven observed paths (Appendix~\ref{app:data}).

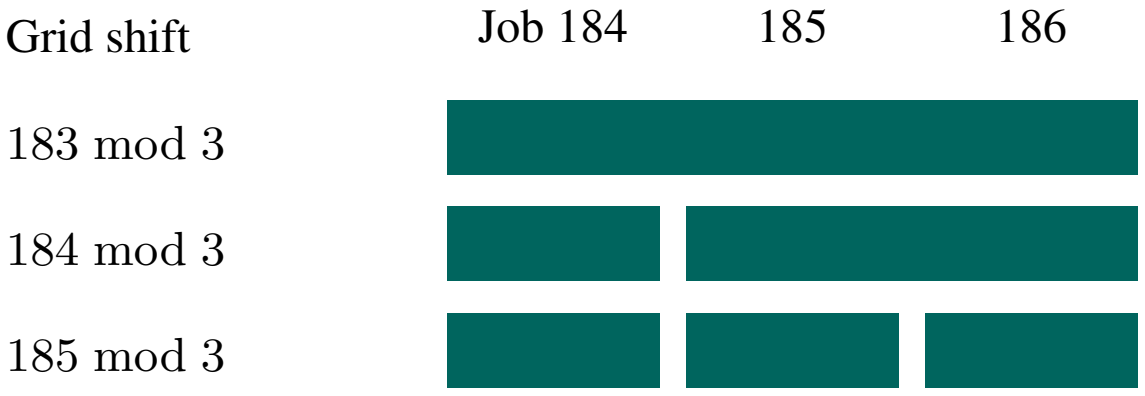
\begin{figure}[t]
\centering
\setlength{\unitlength}{1pt}
\begin{picture}(224,83)
\put(4,70){\small Grid shift}
\put(87,70){\makebox(40,10){\small Job 184}}
\put(132,70){\makebox(40,10){\small 185}}
\put(177,70){\makebox(40,10){\small 186}}
\put(4,50){\small $183\bmod 3$}
\put(4,30){\small $184\bmod 3$}
\put(4,10){\small $185\bmod 3$}
\put(87,47){\color{query}\rule{130pt}{14pt}}
\put(87,27){\color{query}\rule{40pt}{14pt}}
\put(132,27){\color{query}\rule{85pt}{14pt}}
\put(87,7){\color{query}\rule{40pt}{14pt}}
\put(132,7){\color{query}\rule{40pt}{14pt}}
\put(177,7){\color{query}\rule{40pt}{14pt}}
\end{picture}
\caption{A legal triple in FiRA. Bars show intersections with actual grid batches. The shift at 185 also requires a cut at 182. Only two more jobs are safe there, forcing a cut at 184 before the mandatory cut at 185. The three shifts give zero, one and two internal cuts.}
\label{fig:grid}
\end{figure}
\hd{A transition in actual annotations.}
The exploratory FiRA order had $2\to3$ transitions after 182 and 192 replies (Figure~\ref{fig:grid}). The grid's worst ratio over durations was two. With recorded durations, Seven beat the grid by $1.22\%$ but took $1.90\%$ longer than greedy.

\hd{Do duration forecasts help?}
Of eight additional sources, six gave nontrivial comparisons in recorded seconds (2,951 rows). Two policies matched the $13/7$ guarantee of Analytic. Ordered keeps the original order. Regrouped may reorder jobs already known to be necessary (Appendix~\ref{app:forecastpolicy}). Charging one median job time per request reversed its small gain (Table~\ref{tab:forecastgain}). On JudgmentBench it beat greedy by $2.40\%$ on the main order yet lost by a median $0.74\%$ across six orders (Appendix~\ref{app:forecastdata}).

\begin{table}[t]
\centering
\caption{Median paired time savings in percent against Analytic on six additional panels. Estimated and Exact use zero delay. Delay charges one median job time per request on the same estimated-time plans. Exact uses actual durations at planning time, for diagnosis.}\label{tab:forecastgain}
\begin{tabular*}{\columnwidth}{@{\extracolsep{\fill}}lrrr@{}}
\toprule
Policy&Estimated&With delay&Exact\\
\midrule
Ordered&$-0.05$&$-0.14$&$+1.66$\\
Regrouped&$+0.20$&$-0.03$&$+3.34$\\
\bottomrule
\end{tabular*}
\end{table}

\hd{Where does the guarantee help?}
Five of 36 additional orders had a $2\to3$ transition. We made each legal triple in turn ten times as slow per job as the slowest paid job. Across 11,439 placements, comparing the worst on each path, Analytic beat the grid on all five such paths and lost on the other 31. At the observed maximum the counts were four of five and seven of 31. On the first twelve rows of Credential and Spatial in file order, the full-tree optima were $5/3$ for MCC and $7/4$ for macro-F1. With exact forecasts the $7/4$ rule took a median $1.00\%$ longer than Analytic on the six main orders (Appendix~\ref{app:diagnostic}).

\hd{Can we change the order?}
Only three macro-F1 tests needed agreements. The Magnitude rule of \citet{f1} saved 139 labels. A post hoc rule that takes $00$ before $11$ saved 141. Both skipped 129 purchases on MultiPref (Figure~\ref{fig:orders}). There, requests fell from 87 to 44 and service from 34,114 to 16,621 seconds. Median time savings across nine panels were zero for both rules.

For MCC, decreasing width saved 330 of 4,054 labels and 164 of 1,420 greedy requests. Median paired time savings were $2.84\%$ (Table~\ref{tab:orders}). Each order sets a new label budget and a new hindsight comparison.
\section{Choosing a policy}
Greedy minimizes requests for a fixed order. At cap three, the grid guarantees $5/3$ if no answer path permits a $2\to3$ transition. For MCC the seven-seed policy guarantees $13/7$, with tighter options for fewer widths. The threshold trades robustness for a better consistency bound.

Our results assume synchronous service. If job durations differ by a factor of at most $B$, greedy already achieves the sharp deterministic bound $2B/(B+1)$ for both scores (Appendix~\ref{app:finite}).

\section*{Impact Statement}
A winner can lose on a subgroup or a new table. Label noise can reverse a verdict. Archived times cannot establish live throughput or fair pay.
\label{mainend}
\clearpage
\appendix
\onecolumn
\section{A finite characterization at caps two and three}
\label{app:causal-flow}

Fix a nontrivial prediction instance, a score and a query order before
choosing a policy. Take an unresolved empty prefix, $b\in\{2,3\}$, $p\ge b$ workers, zero excess and $0\le d<\infty$.
The label alphabet $\mathcal Y$ is finite. Every label vector is possible for every
positive duration vector. The synchronous model commits to a whole
batch before seeing any of its answers or durations. A policy may
remember all past answers and durations, and must be safe for every
seed. Write $\rho_*$ for the infimum over such policies of
\[
  \sup_{y\in\mathcal Y^N,\ t\in(0,\infty)^N}
  \frac{\mathbb E_\omega T(y,t;\omega)}{T^*(y,t)} ,
\]
where the supremum ranges over complete label vectors $y$ and positive
duration vectors $t$, both chosen before the seed $\omega$. Here $T^*$
is the fastest legal synchronous partition for that input. We do not
charge for computing the policy.

Build the finite tree of label prefixes, truncating each path at its
first decisive prefix, or at $N$ in the absence of a decision. Its root
is $\varnothing$. For a node $h$ let $i=|h|$, and write $u|_j$ for the
length-$j$ prefix of $u$. For a nonleaf $h$ set
\[
  c(h)=Q(h)-i=\min\{b,T(h)-i\}.
\]
Thus lengths $1,\ldots,c(h)$ are legal regardless of future replies.
Every extension by at most $c(h)$ labels occurs in the tree, including
any that reach a leaf exactly at the endpoint.

Introduce a nonnegative variable $x_h$ for every node and nonnegative
variables $e_{h,\ell}$ for every nonleaf and $1\le\ell\le c(h)$.
Interpret $e_{h,\ell}$ as the probability, on any fixed path through
$h$, of reaching boundary $h$ and issuing $\ell$ jobs there. This is
an unconditional probability over the seed, not a probability under a
distribution of labels. Each such variable is shared by \emph{all}
answer strings of that length. Set nonexistent edge variables to zero.
Minimize $\eta\ge0$ subject to
\begin{align*}
 x_{\varnothing}&=1,\\
 \sum_{\ell=1}^{c(h)} e_{h,\ell}&=x_h
                 &&\text{for every nonleaf }h,\\
 x_u&=\sum_{\ell=1}^{\min\{b,|u|\}}
               e_{u|_{|u|-\ell},\ell}
                 &&\text{for every nonroot }u .
\end{align*}
Finally, for every nonleaf $h$ of depth $i$, every legal length $\ell$
and every descendant $u$ of $h$ of depth $i+\ell$, impose
\begin{equation}\label{eq:window-cuts}
    \sum_{j=1}^{\ell-1}x_{u|_{i+j}}\le\eta .
\end{equation}
This counts cuts inside a possible comparator batch even on runs
that skip its starting boundary. Denote the minimum by $\eta_*$.

\hd{Full statement of Theorem~\ref{th:flow}.}
Under these assumptions, $\rho_*=1+\eta_*$. There is an optimal
randomized policy whose choices use only labels already received,
the fixed instance and its random seed. The value is independent of
the finite common delay $d$. No bound on the size of the prefix tree
in terms of a polynomial in $N$ is asserted.

\begin{proof}
Given a feasible flow, at a reached nonleaf with $x_h>0$ draw length
$\ell$ with probability $e_{h,\ell}/x_h$. Use a singleton as a legal
fallback at a nonleaf of zero mass. Every chosen length respects the
endpoint, and each move advances by at least one. Induction along any
fixed label path gives reach probability $x_u$ at every node $u$.
Indeed, the possible last edges into $u$ are disjoint events indexed by
their starting depths, and their probabilities add exactly as in the
incoming equation. In particular all the mass variables are at most
one. A singleton policy is feasible with $\eta=b-1$, so the program
attains its optimum by compactness after imposing $\eta\le b-1$.

For the upper bound fix an input and an optimal comparator partition.
A segment $I$ in either partition costs
$d+\max_{j\in I}t_j$ because $p\ge b$. Split the policy's batches at
comparator boundaries. This can only increase their total charge.
Within each comparator segment $I$, every resulting piece costs at
most the charge for $I$, including the delay. The number of pieces
equals one plus the number of policy cuts strictly inside $I$.
By~\eqref{eq:window-cuts} its expectation is at most $1+\eta$.
Summing proves the desired upper bound.

Conversely take any safe policy with finite worst-case ratio $R$.
At every reached nonleaf it must issue a batch almost surely, since failing to finish with positive probability would make $R$ infinite.
For $L>1$ run it conceptually on the \emph{same} reference durations
$t_j=L^j$ on every label path. Define $x_h$ and $e_{h,\ell}$ by the
unconditional probabilities of the corresponding events in these
runs. Reaching boundary $h$ is decided before seeing any reply past
$h$. The request made there also precedes all later replies. Thus the
probabilities are independent of the extension of $h$, even when the
policy uses past durations. Safety and the disjoint alternatives for
the previous boundary give all the flow equations.

To check one constraint fix $h,\ell,u$ and any complete label vector
extending $u$. Keep the reference durations through $i=|h|$, set all
jobs in $(i,i+\ell]$ to $M=L^{i+1}$, and set later durations to one.
This test input is fixed independently of the seed. A cut after job
$k$ is determined by the choice of the batch ending at or crossing
$k$, hence by the seed and observations strictly before job $k$.
There are at most two internal cuts to consider, at $i+1$ and $i+2$
when present. The modified and reference inputs agree through $i+1$,
including the duration of that first long job. Coupling their seeds
therefore preserves every internal cut event. The expected time on
the test input is at least
\[
   M\left(1+\sum_{j=1}^{\ell-1}x_{u|_{i+j}}\right),
\]
since each separate batch meeting the window costs at least $M$.
A comparator takes singletons before the window, buys the whole
window legally, and continues singly if needed. It costs at most
\[
    M+\sum_{j=1}^{i}L^j+N(1+d)
      \le M\left(1+\frac{1}{L-1}+\frac{N(1+d)}L\right).
\]
The correction is uniform over the finite tree. The \emph{same}
reference flow therefore satisfies every window constraint with
$\eta=R(1+1/(L-1)+N(1+d)/L)-1$. Taking $L\to\infty$ yields
$\eta_*\le R-1$. Taking the infimum over policies proves equality.
\end{proof}

At cap two the only possible internal cut is at $i+1$. At cap three
the extra cut is covered because the first long duration matches
the reference exactly. For a length-four window the decision to cut
at $i+3$ could already use a changed duration at $i+2$, so the same
coupling does not establish the converse at larger caps.

\paragraph{Relation to standard representations.}
On fixed reference times, assign dummy uniform probabilities to labels. The state-action occupancy of prefix $h$ and length $\ell$ before absorption is $|\mathcal Y|^{-|h|}e_{h,\ell}$. Normalization cancels the dummy weight, as in finite occupancy equivalence \citep{occupancy}. The analysis still takes a supremum over answers. The new restriction is that one such representation must serve every hidden-duration test.
\section{A sharp bound from the length of an alternating run}\label{app:alternation}

We prove Theorem~\ref{th:alt}. Fix the order, take $b=3$ and count permissions at all unresolved prefixes. The proof needs only the stopping tree and its nondecreasing endpoints. In particular, it applies when the terminal sign is an arbitrary function of the complete answer string. A terminal tie at the full read is allowed.

\subsection{A policy using only an upper bound on the run length}\label{app:alt-policy}
Suppose the word $(2,3)^{k+1}$ occurs on no path. Set $m=k+1$ and $K=2m+1$. Simulate $K$ seeds, choosing one uniformly for actual execution. At prefix $i$, the counts $(x,y,z)$ specify how many seeds are committed to boundaries $i,i+1,i+2$. Initially every seed is at zero. The policy keeps the counts $(x,y,z)$, the previous permission $p$ (initially one) and a counter $t$ (initially zero). It records the number of consecutive completed $2,3$ pairs at the end of the history, disregarding a single trailing two. For $p=1$ set $t=0$. On seeing $q=q_i$, update it to
\[
 s=\begin{cases}
 t+1 &(p,q)=(2,3),\\
 t &(p,q)=(3,2),\\
 0 &\text{otherwise}.
 \end{cases}
\]
This permits $s=0$ when the run restarts. In particular a second successive two erases the previous count. Always $0\le s\le k$.

\paragraph{A direct split.}
In a first construction, the following entries are the numbers of arrivals sent one, two and three positions forward:
\[
\begin{array}{cc|ccc}
 p&q&1&2&3\\\hline
 3&2&0&x&0\\
 3&3&0&m-z&K-m-y\\
 1,2&1&x&0&0\\
 1,2&2&x-1&1&0\\
 1,2&3&x-(m-s)-1&m-s&1
\end{array}
\]
At a reached boundary, reconstruct any skipped prefix updates from the answers just received, assigning shorter jumps to lower seed indices. The assignments depend only on this prefix and the known bound $k$.

We maintain $(K,0,0)$ after a singleton, $z=0$ and $m-t\le x\le K-1$ after a pair, and $m-t\le y\le m,\ 1\le z\le m$ after a triple. Thus $x\ge1$. From a triple, the two possible updates give $(y,K-y,0)$ and $(y,m,m+1-y)$. Both have $x+x'=K-z\le K-1$, where $x'$ denotes the first coordinate after updating. From a singleton or pair a new singleton resets all counts, a pair gives $(K-1,1,0)$, and a triple gives $(m+s,m-s,1)$. For the last split after a pair we have $x\ge m-t=m-s+1$, proving nonnegativity. All invariants follow, including when $k=0$. The pair and triple bounds give at most $K-1$ internal cuts per window, as required.

\paragraph{A second split for the replays.}
The following alternative keeps the three counts nearly equal on an unrestricted stretch starting at a reset. The new state is $(a,b',c)$, written with $b'$ to distinguish the count from the batch cap. Send $a-y,b'-z,c$ of the $x$ arrivals to the next one, two and three positions respectively.
\[
\begin{array}{cc|lll}
p&q&a&b'&c\\\hline
1,2&1&K&0&0\\
1,2,3&2&\max(y,m-s)&K-a&0\\
3&3&y&K-y-c&\min(x,m)\\
2&3&y&\lfloor(K-a)/2\rfloor&K-a-b'\\
1&3&\lfloor K/3\rfloor&\lfloor(K-a)/2\rfloor&K-a-b'
\end{array}
\]
Monotonicity of $Q$ excludes $(3,1)$. Break assignment ties by seed index. A seed that jumps over some prefixes can reconstruct the intervening virtual moves in order upon receiving its answers. They require only permissions on that observed prefix. This gives a causal policy even though the proof keeps counts for all seeds.

\paragraph{Feasibility.}
We maintain the following conditions just before each update:
\[
\begin{array}{cl}
 p=1 &(x,y,z)=(K,0,0),\\
 p=2 &z=0,\quad m-t\le x\le K-1,\\
 p=3 &1\le x\le m+t,\quad 1\le y,z\le m .
\end{array}
\]
A singleton resets all seeds, since $z=0$. For a pair with $p\ne3$, we have $z=0$ and $y\le K-1$, so the new pair satisfies the bounds and requires no negative count. For a pair with $p=3$, both $y$ and $m-t$ are at most $m$, so $K-a\ge z$. Moreover $x+y\le K-1$ and $x+m-t\le2m=K-1$, proving $x+a\le K-1$.

For a triple at a reset the balanced thirds are positive and at most $m$. After a pair, $s=t+1\le m-1$ implies $2\le m-t\le x\le2m$. The two parts of $x$ lie in $[1,m]$, and $1\le a=y=K-x\le m+s$. After a triple, $a=y$ and $b'=z+\max(0,x-m)$. If $x>m$ then $b'=m+1-y\le m$, and otherwise $b'=z$. Thus $b'\ge z$, both $b',c$ lie in $[1,m]$ and $x+a=K-z\le K-1$. This proves the invariant and feasibility of every split.

\paragraph{Cost.}
After a pair the first internal position holds at most $K-1$ cuts. After a triple, the two internal positions together have $x+a\le K-1$ cuts. This also covers shorter legal windows. The last permission is one, hence every seed reaches the terminal boundary. Lemma~\ref{lem:fixed} gives $1+(K-1)/K$.

\subsection{Why arbitrary binary stopping rules can require the full bound}\label{app:alt-sharp}

The lower bound from a single long run in Section~\ref{sec:pattern} suffices for the qualitative criterion. For a sharp result at each fixed $k$, we need different futures of the same prefix.

\paragraph{A finite family of sign functions.}
Let $R_j$ read $j$ bits and return $-1$ or $+1$ according as its last bit is zero or one. For $0\le t\le k$ let $U_t(0)=R_3$. For integer $H\ge1$, the following table specifies the two children of each node.
\[
\begin{array}{c|cc}
 &0&1\\\hline
 U_t(H)& U_0(H-1)&V_t(H)\\
 V_t(H)& R_1& U_{t+1}(H-1)\ \text{if }t<k,\quad R_2\ \text{if }t=k .
\end{array}
\]
Start at $U_0(H)$ and ignore unused bits of a string of length $2H+3$. Both signs are possible at every internal node. Thus stopping at the displayed leaves is exactly first strict certification. Each $U$ has nearest leaf at distance three, each $V$ at distance two. A direct $U$ child creates two consecutive threes and resets the run. A passage through a $V$ to another $U$ appends one pair. The root tree therefore has $k(\T)=\min(k,H)$, attained by taking as many passages through $V$ to $U$ as possible.

\paragraph{A bound that holds on both children.}
Fix an optimal flow on this tree. Write $D=1/(2-\rho_*)$, finite by the upper bound, and on a path put $\lambda_j=D\Pr(\text{cut after job }j)$. Legal windows have at most $D-1$ internal mass. The batch covering job $i+1$ must end by $Q_i$, so the mass on $(i,Q_i]$ is at least $D$. The value of $\lambda_{i+1}$ is common to all descendants of a depth-$i$ prefix. Indeed, the batch containing that job is chosen using only observations through depth $i$, even on runs skipping $i$.

On a $3,2$ transition starting at depth $i$,
\[
 \lambda_{i+1}+\lambda_{i+2}\le D-1,\qquad
 \lambda_{i+2}+\lambda_{i+3}\ge D,\qquad
 \lambda_{i+1}\le \lambda_{i+3}-1 .
\]
On $3,2,2$ the last pair gives $\lambda_{i+3}\le D-1$. From any $U_0(H)$ with $H\ge k+1$, take $k$ passages through $V$ to reach $U_k$, then choose $V_k,R_2$. This proves $\lambda_{i+1}\le D-F_0$ at the starting node for $F_0=k+2$.

\paragraph{Amplification by branching.}
Suppose the bound $\lambda_{i+1}\le D-F_n$ holds at every $U_0(H)$ of depth $i$ with $H\ge h_n$, starting with $h_0=k+1$. From a $U_k$ at depth $j$ with $H\ge h_n+3$, take three direct $U_0$ children in succession. Applying the bound at depths $j+2,j+3$ gives $\lambda_{j+3},\lambda_{j+4}\le D-F_n$. The three positions $j+2,j+3,j+4$ contain a cut on every run. Therefore
\[
 \lambda_{j+2}\ge 2F_n-D,\qquad \lambda_{j+1}\le D-(2F_n-D+1).
\]
Propagate this through the preceding $k$ passages via $V$. The shared first cut at each node permits this restriction on every continuation. We obtain
\[
 h_{n+1}=h_n+k+3,\qquad F_{n+1}=k+1+2F_n-D,\qquad
 F_n=D-k-1+2^n(2k+3-D).
\]
These inductions concern occurrences within one finite tree, with the same $D$ throughout. At a root with $H\ge h_n$, the first child can be a triple. Then $\lambda_1+\lambda_2+\lambda_3\ge D$ and $\lambda_2+\lambda_3\le D-1$, so $\lambda_1\ge1$. Consequently $F_n\le D-1$ and
\[
 D\ge 2k+3-k\,2^{-n},\qquad
 \rho_*\ge 2-\frac{1}{2k+3-k\,2^{-n}} .
\]
Taking a sequence of finite trees with $H=h_n$ proves the claimed supremum by Theorem~\ref{th:flow}. For any $N\ge 2k+5$, the displayed lower bound holds for some tree on $N$ bits with $n=\lfloor (N-2k-5)/(2k+6)\rfloor$, padding with unused bits. At $k=0$ it attains $5/3$. We make no claim of finite attainment for larger $k$ or of realization of this family by a particular metric.
\section{Score-specific proofs}\label{app:guards}
\subsection{Computing macro-F1 permissions}
For a head consisting of the next $h$ labels and the tail of all other unread rows, test whether \emph{some} assignment on the head forces $A$ to win for \emph{every} tail assignment. Repeat with the roles reversed. At $h=0$ this tests the current verdict. If neither side wins, test $h=1,2$ as available. The first successful length is the permission, capped at three and at the number remaining. If all these tests fail, return $\min(3,N-i)$ at depth $i$, including on an inevitable tie. Our local implementation is in \textsf{validation/engine/exact.py}.

\begin{lemma}
Given the observed counts and the four prediction-pair counts in each free block, the directional test needs a constant number of operations on $O(\log(N+2))$-bit integers.
\end{lemma}
\begin{proof}
This is the binary comparison test of \citet[Theorem~3 and Appendix~B]{wengrounds}. The head consists of the next $h$ rows and the tail consists of all later rows. The test asks whether a head assignment forces a strict win over the entire tail. The cited bound applies directly to these two blocks. At cap three we need only $h=0,1,2$ and the two choices of winner.
\end{proof}

\subsection{Alternating permissions for macro-F1}\label{app:stairs}
Set $u=2k+3$, $P=V=k+1$, $q=2u+4$ and $N=P+V+q=3u+3$. Here $q$ counts the prediction pair $10$. Use $P$ copies of $00$ with truth one, then $u$ copies of $10$ with truth zero. This is a realized prefix, paid for in the comparison. Next use $V$ pairs of jobs. Each pair consists of one $11$ and one $10$, in this order for even indices $r$ starting at zero, in reverse order for odd indices. Job $s_r$ begins pair $r$. All $11$ jobs have truth zero on the path and all further $10$ jobs have truth one. Finish with the remaining $q-u-V$ jobs of type $10$. Both classifiers predict both classes, with minority fractions tending to $1/6$.

Let $x$ count true zeros among all $10$ rows and $v$ count them among $11$ rows. Write $s=P+x+v$. After the initial prefix, $A$ scores $(N-s)/(2N-s)$ and $B$ scores $x/(s+q)+(V-v)/(2N-s-q)$. Hence
\[
 -g=\frac{NH}{(s+q)(2N-s-q)(2N-s)},\qquad
 H=(2x-q)(N-x)+(V-v)(2x+q).
\]
All factors in the denominator are positive. A zero on $10$ weakly increases the score difference in favor of $B$ by disagreement monotonicity, and a one on $11$ increases $H$. In each short hypothetical head let $h,l$ count these two types of jobs, respectively. To test whether $B$ can force a win, give the head its favorable answers and the tail its adverse answers. All earlier realized pairs contribute no favorable answers. At this corner $x=u+h$, $V-v=l$. The decisive comparisons are
\[
 H(1,1)=2,\qquad H(2,0)=0,\qquad H(0,2)=-4
\]
where the arguments now denote $h,l$. Each singleton fails. Each intact pair allows $B$ to force a win. After its first actual reply the next two jobs have the same type, so even the tie at $(2,0)$ blocks a strict verdict. The next three include both types. Nor can $A$ force an earlier verdict. For a head of length at most two, put zero on all remaining $10$ jobs. Then $x\ge q-V-2>q/2$ and $H>0$. These tests apply at every pair $r<k$. They show $T_{s_r-1}=s_r+1$ and $T_{s_r}=s_r+3$. The path reaches these prefixes since the stated alternatives exclude either forced verdict on the way. These are precisely the required permissions at cap three.

\subsection{A direct check of the fifteen-row lower bound}
For $c\in\{X,D,Y,Z\}$ let $v_c=w_j(0)$ for an occurrence of $c$. The coefficients in this order are
\[
 \frac{(11,11,-4,-4)}{\sqrt{44}}
       -\frac{(7,-8,7,-8)}{\sqrt{56}}.
\]
Put $S_0=0$ and $R_0=\sum_j |v_{c_j}|$. Add $(1-2y_j)v_{c_j}$ to $S$ and subtract $|v_{c_j}|$ from $R$ at each answer. If $|S_i|\le R_i$, compare $R_i-|S_i|$ with twice the absolute contribution of the next job and twice the sum for the next two jobs. Stop at the first strict crossing or use the remaining cap. This gives the two rows in Section~\ref{sec:coupling}. To compare $a/\sqrt{44}-b/\sqrt{56}$ to zero, use the sign of $56a|a|-44b|b|$. The example does not rely on a floating point tolerance.

The same table distinguishes probability routing from \emph{any} distribution over grid shifts. On path $\mathcal A$, count internal cuts under residues $0,1,2$ in the three windows $[7,9],[9,11],[11,13]$. The count vectors are $(0,1,2),(1,2,0),(2,0,1)$. Under any mixture they sum to three in expectation, so at least one window has at least one expected cut. The uniform grid is optimal within this family in the worst case, yet its factor two is strictly larger than $13/7$.
\section{A direct proof of the seven-seed bound}
\label{app:analytic-seven}

Assume every combination of row labels is feasible and the sign is additive with at most
four different row widths. Order the distinct widths increasingly,
giving them ranks in $\{1,2,3,4\}$, including zero if present.
Let $L_i,U_i$ be the least and greatest total scores possible
after $i$ answers. At an unresolved prefix the deficit
$D_i=\min(-L_i,U_i)$ is nonnegative and cannot increase on a path.
If at least two labels remain, a strict decision can be forced by
some choices of the next two answers exactly when
$W_{i+1}+W_{i+2}>D_i$. Indeed the largest attainable new minimum
is $L_i+W_{i+1}+W_{i+2}$, and the smallest attainable new maximum
is $U_i-W_{i+1}-W_{i+2}$.

Write $q_i=Q_i-i$. If $q_i=2$ and $q_j=3$ for $j>i$,
then $i+2<N$ and
\[
 W_{j+1}+W_{j+2}\le D_j\le D_i<W_{i+1}+W_{i+2}.
\]
Write $[r,s]$ for a pair of ranks sorted increasingly, with
coordinatewise order on sorted pairs. Maintain a set $H$ of pairs,
initially all ten. Whenever $q_i=2$, remove from $H$ every pair
dominating the next rank pair, including that pair itself.
Leave $H$ unchanged otherwise. By the displayed inequality a
triple is possible only when its first two ranks form a pair in $H$.
We call such a pair eligible. The case of exactly two jobs left
rules out a later triple automatically.

\paragraph{Routing.}
On each label path consider seven equally likely seeds.
Just before routing from prefix $i$ write $(x,y,z)$ for their counts
committed to boundaries $i,i+1,i+2$. Only the $x$ seeds can move now.
They initially form $S=(7,0,0)$. The next counts $(x',y',z')$
satisfy
\[
 x'\ge y,\qquad y'\ge z,\qquad x'+y'+z'=7.
\]
The numbers routed to lengths one, two and three are $x'-y,y'-z,z'$.
All counts below are nonnegative integers. Require the state after a
singleton permission to be $S$, after a pair permission to be of type
$A$ with $1\le x\le6,z=0$, and after a triple permission to be of type
$B$ with $x,z\ge1$. When routing from type $B$, impose
$x+x'\le6$. This last condition counts the two internal boundaries of
the preceding legal triple, including seeds that cut twice. The type
$A$ cap counts the internal boundary of a legal pair. Shorter windows
are covered by nonnegativity. Thus every legal comparator segment
has at most six internal cuts over the seven seeds.

\paragraph{Thresholds.}
The thresholds reserve capacity for future cuts. At $(i,H)$ we admit $S$, states of type $A$ with $x\ge a$ and
states of type $B$ with
\[
  x\le7-F,\qquad y\le7-G,\qquad z\le7-J .
\]
For computation pad the rank sequence with ones. At $i=N$ set
$(a,F,G,J)=(1,2,2,2)$. Given the next two ranks $u,v$, let
$H'=H\setminus\{t:t\ge[u,v]\}$. Subscripts $2$ and $3$
mean evaluation at $(i+1,H')$ and $(i+1,H)$ respectively,
so concatenated subscripts denote consecutive transitions.
When $[u,v]\in H$ put
\begin{align*}
 a&=F_3, & G&=\max(2,a),\\
 F&=\max(1+a_2,G_3+J_3-6),&
 J&=\max(2,a_2,G_3).
\end{align*}
Otherwise put
\[
 a=1,\quad G=2,\quad F=1+a_2,\quad J=\max(2,a_2).
\]
All four thresholds are nondecreasing under enlarging $H$, by
backward induction since deletion preserves inclusion and eligibility
adds terms to the maxima. In particular $a_2\le a_3$, so $J=G_3$
when eligible.

We claim throughout that
\begin{align*}
 M(H)&=\max\big(\{2\}\cup\{r+s-4:[r,s]\in H\}\big),\\
 F&\le\max(1+u,M(H)),\\
 2&\le F,G,J\le5,\qquad F+G+J\le14 .
\end{align*}
The first line defines $M(H)\le4$. To prove the bounds by backward
induction, let $w,t$ be the third and fourth upcoming ranks.
If $a_2>1$, then $[v,w]\in H'$ and hence $w<u$.
For $u\ge3$, $H'$ excludes $[4,4]$, giving $M(H')\le3\le u$.
For $u=2$ it also excludes $[3,4]$, giving $M(H')=2$.
Thus
\[
 a_2=F_{23}\le\max(1+w,M(H'))\le u.
\]
This bound also holds when $a_2=1$.

For the other term in $F$, if either $G_3$ or $J_3$ is at most
$M(H)$, then $G_3+J_3-6\le M(H)$ by induction.
Otherwise both exceed $M(H)\ge2$. Hence $[v,w]$ is eligible,
$G_3=F_{33}$ and $J_3=G_{33}>2$. In turn $[w,t]\in H$ and
$G_{33}=F_{333}$. Induction now gives
\[
 G_3+J_3-6\le(1+w)+(1+t)-6\le M(H).
\]
This proves the bound on $F$ and the individual bounds follow
from the recursion. Finally $F=5$ requires $a_2=4$ and $w<u\le4$.
But $J=5$ requires eligibility and $G_3=5$, hence $F_{33}=5$ and
$w=4$. These are incompatible, proving the sum bound.

\paragraph{Feasible moves.}
A singleton cannot follow a triple since the legal endpoints
are nondecreasing. Otherwise $z=0$ and a singleton resets to $S$.
For a pair choose $x'=\max(y,a_2)$, $y'=7-x'$, $z'=0$.
From $S$ or $A$ this is legal since $y\le6$ and $a_2\le4$.
From $B$ we have $y\le6-x$ because $z\ge1$, and
$a_2\le6-x$ because $F\ge1+a_2$.
Also $x'\le7-z$ because $J\ge a_2$ and $y\le7-z$.

A triple is eligible. Choose integer coordinates summing to seven in
the following intervals, dropping $6-x$ for states other than $B$:
\begin{align*}
 \max(1,y)&\le x'\le\min(7-F_3,6-x),\\
 z&\le y'\le7-G_3,\\
 1&\le z'\le7-J_3 .
\end{align*}
From $S$ or $A$ we have $y\le7-F_3$ since $x\ge a=F_3$.
From $B$ we have $y\le7-F_3$ and $z\le7-G_3$ by $G,J$,
and $\max(1,y)\le6-x$ since $x\le5$ and $z\ge1$.
When $y\ge1$, the lower endpoints sum to $y+z+1\le7$. When $y<1$, they sum to $2+z\le7$. The upper endpoints sum to at least seven by
$F_3+G_3+J_3\le14$ and, if $6-x$ binds,
$x\le7-F\le13-G_3-J_3$. Start at the lower endpoints and distribute the remaining units without exceeding the upper endpoints. Thus an integer choice exists.
This proves feasibility at every step, including at the root.

The thresholds use only the known rank sequence and can be
precomputed in one backward pass over the sixteen possible
downward closed sets $H$. Use any deterministic feasible split and
assign the actual seed names in increasing order to increasing
lengths. A sampled seed can reconstruct all skipped prefix decisions
upon reaching a boundary since the earlier answers are then known.
No choice uses a future answer. A terminal prefix is preceded by
$q_i=1$, so all seven seeds arrive there. The expected cut count is at
most $6/7$ in each comparator segment, giving the ratio $13/7$ by
splitting batches at comparator boundaries.
\section{Fewer distinct widths}
For a single width Section~\ref{sec:structure} gives the matching upper and lower bounds $5/3$. For the two intermediate cases we scale the same invariant. A mass of one is the slack left in every legal window. Seed counts are obtained by multiplying all masses by the same factor. Thus after a pair the bound is $1\le x\le D-1$ and after a triple the two internal masses must sum to at most $D-1$, where $D$ now denotes total mass. The rank pairs and the initial set $H$ use the smaller alphabet. The base thresholds remain $(1,2,2,2)$.
\subsection{The sharp ratio with three widths}
\label{app:three-width}

At cap three with at least three workers, restricting binary MCC to
instances with at most three distinct row widths gives the sharp
ratio $20/11$. The upper bound applies to any additive sign with that
width restriction, with the same assumptions as the seven-seed proof.

\paragraph{Upper bound.}
Use eleven seeds of mass $1/2$ each in the routing calculation,
so the total mass is $D=11/2$. A unit of mass now represents two
seeds. Replace seven by $D$ and six by $D-1$ throughout the routing
argument, including the term $G_3+J_3-(D-1)$ in the recursion for
$F$. Retain the lower bounds one and two. The integral interval
argument works in half-units by doubling all endpoints. The only
bounds needed are $2\le F,G,J\le D-1$, $a_2\le D-1$ and
$F+G+J\le2D$. Indeed, in the triple transition the last inequality
at the successor ensures that the upper endpoints sum to at least
$D$ before imposing $D-1-x$. If this last cap binds, the same
conclusion follows from $x\le2D-1-G_3-J_3$.

Use ranks $1,2,3$. Put
\[
 M(H)=\max\big(\{2\}\cup\{r+s-5/2:[r,s]\in H\}\big)
 \le 7/2 .
\]
The same backward induction gives $a_2\le u$,
$F\le\max(1+u,M(H))$ and $2\le F,G,J\le4$.
In detail, if $a_2>1$, then $w<u$ and
$M(H')\le5/2$ for $u=3$, or $M(H')=2$ for $u=2$.
Thus $a_2=F_{23}\le u$. If both $G_3,J_3$ exceed $M(H)$
then $[w,t]\in H$ and
$G_3+J_3-9/2\le w+t-5/2\le M(H)$.
Otherwise that term is at most $M(H)$ since each summand is at most four.

It remains to show $F+G+J\le11$. As before, $F=4$ implies
$u=3$ and $w<3$, $G=4$ implies $v=3$ and $t<3$, and
$J=4$ implies $w=3$. In particular $F,J$ cannot both be four.
Since all thresholds are half-integral, only two cases can violate
the sum bound.
\begin{itemize}
\item If $(F,G,J)=(7/2,4,4)$, then $w=3$ forces $a_2=1$.
So $F=7/2$ requires $G_3=J_3=4$. But $J_3=4$ forces $t=3$,
contradicting $G=4$.
\item If $(F,G,J)=(4,4,7/2)$, then $a_2=F_{23}=3$ and
$w<3$. Write $s$ for the fifth upcoming rank.
At the state indexed by $23$ the pair set is $H'$ and
$M(H')\le5/2$. Thus $F_{23}=3$ requires $a_{232}=2$,
forcing $s<w$. Meanwhile $J=G_3=F_{33}=7/2$.
Since $a_{332}\le w\le2$, the only way to have $F_{33}=7/2$
is $G_{333}=J_{333}=4$. But $G_{333}=4$ requires $s=3$,
a contradiction.
\end{itemize}
The terminal defaults cannot trigger any of these high-threshold
cases. Every comparator segment therefore has at most nine internal
cuts counted over eleven seeds, giving $1+9/11$.

\paragraph{Lower bound.}
Use $X=00$, $Y=10$, $Z=11$ and the following order and truths:
\[
\begin{array}{r@{\quad}l}
\text{order}&\mathtt{XZZYYXXZZZY}\\
A&\mathtt{00001101001}\\
B&\mathtt{00110010101}.
\end{array}
\]
The predicted zero counts are $3,6$. Up to a positive common scale,
the contributions under truth zero for $X,Y,Z$ are
$8/\sqrt{24}-5/\sqrt{30}$,
$-3/\sqrt{24}-5/\sqrt{30}$ and
$-3/\sqrt{24}+6/\sqrt{30}$. Under truth one the signs reverse.
For a seen sum $S$ and unread sum of absolute magnitudes $R$,
a strict sign is forced when $|S|>R$. To obtain $q_i$, take the first
$k$ with twice the sum of the next $k$ magnitudes exceeding $R-|S|$,
capped at three and the remaining length. This gives
\[
\begin{array}{c|ccccccccc}
 i&2&3&4&5&6&7&8&9&10\\\hline
 q_i(A)&3&2&3&2&3&2&2&1&0\\
 q_i(B)&3&3&2&3&2&3&2&2&1 .
\end{array}
\]
Here $\tau_A=10$ and $\tau_B=11$. The zero at the terminal node denotes no further request. Use the four windows
$[3,5],[5,7],[7,9],[9,10]$ on $A$ and
$[4,6],[6,8],[8,10],[10,11]$ on $B$. As in the four-width
lower bound, let $a_j,b_j$ denote boundary probabilities and
$x=a_3=b_3$. The common first two answers give $a_4\le x+b_4$.
The first $A$ window contributes $x+a_4$ cuts. The remaining three
contribute at least $3-a_4$ since there must be a boundary in each of
$\{4,5\},\{6,7\},\{8,9\}$. The four $B$ windows contribute
at least $3+b_4$ using $\{5,6\},\{7,8\},\{9,10\}$.
Weighting the last three $A$ windows twice gives
\[
 11\eta\ge x+a_4+2(3-a_4)+3+b_4\ge9 .
\]
The prefix-flow characterization now gives the matching ratio.
\subsection{The sharp ratio with two widths}
\label{app:two-width}

For binary MCC with at most two distinct row widths, the sharp
ratio under the same assumptions is $23/13$.

\paragraph{Upper bound.}
Use thirteen seeds, each of mass $1/3$, so the total mass is
$D=13/3$ and the budget for internal cuts is $D-1=10/3$.
In the seven-seed proof again replace seven by $D$ and six by
$D-1$, leaving the lower bounds one and two unchanged.
The routing intervals now use thirds. With ranks $1,2$ set
\[
 M(H)=\max\big(\{2\}\cup\{r+s-4/3:[r,s]\in H\}\big)
 \le 8/3.
\]
The induction gives $a_2\le u$, $F\le\max(1+u,M(H))$ and
$2\le F,G,J\le3$. Indeed, $a_2>1$ implies $w<u=2$,
and $H'$ excludes $[2,2]$, so $M(H')=2$ and $F_{23}\le2$.
If both $G_3,J_3$ exceed $M(H)$ then $[w,t]\in H$ and
$G_3+J_3-10/3\le w+t-4/3\le M(H)$. Otherwise that term
is at most $M(H)$ because each summand is at most three.
Now $F=3$ requires $w<u=2$, whereas $J=3$ requires $w=2$.
At least one of $F,J$ is therefore at most $8/3$ by the
third-unit granularity. Hence $F+G+J\le26/3=2D$.
The same interval proof gives at most ten cuts over thirteen seeds.

\paragraph{Lower bound.}
Let $X=00$, $Y=10$, $Z=11$ and take
$\mathtt{YYXXXXXYYXZYYZZZZZ}$. The predicted zero counts
are $6$ and $12$, so both prediction norms coincide.
Up to a common positive factor the contributions for truth zero
are $1,-2,1$ on $X,Y,Z$ respectively, with opposite contributions
for truth one.

Consider four label paths. The first six votes are positive on
all of them. The following table gives the next signs, with all
unspecified signs positive, and a boundary index $k$:
\[
\begin{array}{c|l|r|r}
 & \text{signs from job 7} & k&\tau\\\hline
 A & +-+-+      & 7 &12\\
 B & -+---+     & 8 &13\\
 C & ----+-+-+  &11 &16\\
 D & -----+-+-+ &12 &17
\end{array}
\]
On each path,
$(q_{k-1},q_k,q_{k+1},q_{k+2},q_{k+3})=(3,2,3,2,2)$,
and $q_8=3$ on path $D$. To check these values, let $S$ be the
signed sum seen and $R$ the sum of unread magnitudes. A strict decision
is possible within $l$ more labels exactly when twice the sum of their
magnitudes exceeds $R-|S|$. The permissions also respect the remaining
length and cap. For instance, on $A$ at prefixes 6 through 10 the
successive values of $(R-|S|)/2$ are $4,3,3,1,1$.

Set $\delta=1-\eta$ and let $x_j$ denote the boundary probability
after job $j$ on the path under consideration. A legal triple
starting at job $j$ implies $x_j+x_{j+1}\le1-\delta$. If $q_j=2$,
the monotonicity of endpoints forces $x_{j+1}+x_{j+2}\ge1$.
Thus the five permissions give
\[
 x_k\le x_{k+2}-\delta
     \le x_{k+4}-2\delta
     \le 1-3\delta ,
\]
where the last inequality uses the legal pair starting at job $k+4$.

Work now on path $D$. A cut at $j$ is decided strictly before
seeing answer $j$. Paths $A,B,C$ agree with $D$ through positions
$6,7,10$, respectively. Transferring their three bounds, and using
the fourth bound directly on $D$, gives
\[
 x_7,x_8,x_{11},x_{12}\le1-3\delta .
\]
Every three consecutive boundary positions before the stop contain
a cut on each seed. Thus $x_{10}+x_{11}+x_{12}\ge1$.
The triple allowed by $q_8=3$ yields $x_9+x_{10}\le1-\delta$,
so $x_9\le2-7\delta$. Finally
\[
 1\le x_7+x_8+x_9\le4-13\delta .
\]
Hence $\delta\le3/13$, giving $1+\eta\ge23/13$.

\section{Reproducing the algorithms}\label{app:policies}
\hd{Threshold policy.}
For each $i$ and each downward closed set, compute the four thresholds backward using only predictions. At the current permission remove the appropriate pairs if it is two. In the triple intervals take the smallest feasible $x'$ and then the smallest feasible $y'$, leaving $z'=D-x'-y'$. Sorting the arrived seed indices determines individual jumps. Each policy has a constant number of possible sets and counts. Prediction preprocessing, interpreting the labels, and reconstructing skipped decisions together take linear time in the stated word model. The scripts use ranks starting at one for the two- and three-width proofs and at zero externally for the four-width proof.

\hd{Frozen seven-seed implementation.}
Our primary empirical policy predates the hand proof. It uses only four upcoming ranks and a finite table. A state consists of the last permission and the triple $(x,y,z)$. With the root counted as a preceding singleton, there are $1+6+21=28$ states. A context consists of $H$ and the four upcoming ranks, padded at the end by the lowest rank. There are $16\cdot4^4=4096$ contexts.

Start with all states at each context. Simultaneously delete a state if some allowed current permission has no legal split satisfying the cut constraints and landing in a retained state for \emph{every} possible incoming fifth rank. Require $q_i\ge q_{i-1}-1$ and allow $q_i=3$ only for a surviving rank pair. Apply the removal for $q_i=2$ and shift the four ranks left. At convergence choose the lexicographically first feasible split $(r,s,t)$. The root survives at every context. Since the test includes every real continuation, induction proves the same cut bound for this implementation. The table stabilizes on pass 14 with 94,735 context-state pairs. There are 162,067 admissible routing cases and 648,268 successor checks. These are finite computations. The independent analytic construction does not require their outcome. The two policies can differ even for order $00,00,00,01,10$ with labels $00001$. Their first splits are $(1,3,3)$ for the table and $(1,2,4)$ for the threshold policy.

\hd{Simple width comparator.}
For $m$ distinct widths set $K=2m+1$. Write $l_j$ for the increasing rank of job $j$, starting at one. Use the same count updates with $K$ seeds. At a preceding triple, send all arrivals to length two if $q_i=2$. If $q_i=3$, route $(0,m-z,K-y-m)$ to lengths one through three. In all other states send $(x,0,0)$ for a singleton, $(x-1,1,0)$ for a pair and $(x-l_{i+2}-1,l_{i+2},1)$ for a triple.

Here is a check of the rule. At prefix $i$ with preceding pair or triple we have $x\ge l_i$. With a preceding triple also $l_{i+1}\le y\le m$ and $z\le m$. Initially all seeds are at zero. From a preceding pair into a triple, $l_i>l_{i+2}$ by Lemma~\ref{lem:descent}. From a singleton, $x=K$. Each displayed split now preserves the bounds by substitution and sends at least one seed to the longest endpoint. Two internal cuts would have to be consecutive inside a legal triple. At the first such cut the preceding permission is three, so the current permission is at least two by monotonicity and the rule sends no seed one step. Thus at most one cut per seed occurs and at least one seed traverses the whole window. This yields $2-1/K$. The code uses the same increasing seed order for both implementations.

\hd{Computational cross-checks.}
The two-, three- and four-width lower tables were independently reconstructed from $2^{18}$, $2^{11}$ and $2^{15}$ binary truths. For threshold routing, prepend each possible rank to every suffix summary reached from the terminal initialization until closure. For each resulting state test all admitted counts and allowed moves. With two, three and four ranks the check covered 66, 325 and 1,015 distinct suffix summaries and 24,023, 453,703 and 2,731,919 transitions of the routing rule, respectively. These checks supplement the algebraic proofs. They are separate from empirical replays.
\section{Why the batch cap matters}\label{app:large}
Here the order is supplied, the number of workers is at least the cap, and the supremum allows all binary prediction arrays. At cap one there is no choice. At cap two each legal pair is left intact by at least one of the two shifted grids, so the upper bound is $3/2$ by Lemma~\ref{lem:fixed}. Two overlapping legal pairs, as in the balanced eight-vote example, cannot both be intact. Theorem~\ref{th:flow} gives the matching lower bound for both metrics.

\subsection{An obstruction at any larger cap}
For $b\ge4$ greedy still gives two. To obtain lower bounds without assuming the converse of Theorem~\ref{th:flow} at these caps, fix one label path with $K+1$ successive disjoint blocks of boundary indices $[s_r,e_r]$, $0\le r\le K$, separated by at least one position. For $r<K$ put $u_r=s_{r+1}-1$ and suppose
\[
                 Q_{s_r-1}=u_r,\qquad Q_{e_r}\ge e_{r+1}+1 .
\]
On the $r$th input make three jobs $e_r+1,u_r+1,e_{r+1}+1$ long, each of duration $M_r=L^{r+1}$, $L>1$. Keep the first two long jobs of each earlier input at their original durations. All remaining jobs have duration one. The inputs are fixed independently of the seed. Neighboring inputs agree through job $e_{r+1}$. For any policy using past times, the event of a cut in block $r+1$ is the same under coupled seeds on those two inputs. Write $x_r$ for the probability of a cut in block $r$ on input $r$, using the last input for $x_K$.

Without a cut in block $r$, the batch containing job $s_r$ must end in $[e_r+1,u_r]$, separating the first two long jobs. A cut in block $r+1$ separates the last two. Hence expected cost is at least $M_r(2-x_r+x_{r+1})$. The comparator can reach $e_r$ singly, group $(e_r,e_{r+1}+1]$ and finish singly at cost at most $M_r+O_{N,d}(L^r)$. Summing the normalized inequalities shows that some input has ratio at least $(2-1/K)/(1+O_{N,d}(1/L))$. First send $L$ to infinity and then let $K$ grow.

For binary macro-F1 take singleton blocks $s_r=e_r$ at the pair starts in Appendix~\ref{app:stairs}. The earliest attainable verdicts there were computed before imposing the cap, so the same conditions hold at every larger cap.

\hd{Binary MCC realization.}
Use $m\ge2$ cycles, using $m$ here as a repetition count. Take $(b+1)m$ copies each of $00$ and $11$, called ordinary jobs, $m$ copies of $D=01$ and $3m$ copies of $Y=10$. The predicted zero counts are $(b+2)m,(b+4)m$ and sum to $N=2(b+3)m$. After positive scaling, the additive sign uses votes of either sign with magnitudes $1,b+4,b+2$ for ordinary, $D,Y$ respectively. Indeed the two prediction normalizations coincide, and the centered contribution divided by $2m$ has these magnitudes. The positive answer is zero except on $Y$. All weights sum to $6(b+2)m$.

Set $G=2b+2$. Start with $2m$ copies of $Y$ and $(b+2)m-G$ ordinary jobs, all voting positively. Use $m$ cycles of $b$ ordinary jobs followed by $D,Y$, and then $G$ ordinary jobs. Give this entire suffix negative votes. The ordinary jobs may be taken first from $00$ and then from $11$. Half the total weight is $3(b+2)m$. The prefix contributes $3(b+2)m-G$ positive weight. With $R$ weight unread the negative votes therefore total at most $3(b+2)m+G-R$. During the cycles the positive side needs strictly more than $G$ additional weight. The negative side cannot force a victory while at least $G$ weight remains unread, even if every earlier vote in the suffix is negative.

Use the first two ordinary positions in each cycle as one block and its $D$ as the next. From just before an ordinary block the cap binds at the last ordinary job of that cycle. From just after the block, the $b-2$ intervening jobs and $D$ have weight exactly $G$. It is safe to include $Y$. From just before $D$, the first possible victory uses $D,Y$. After $D$ returns, $Y$ and the next two ordinary jobs have weight $b+4\le G$, permitting the next four jobs together. These tests apply through the penultimate block, with the final $D$ as the terminal block. They give the two required endpoint conditions for $2m-1$ transitions. Both models are nonconstant. Agreement rows have positive weight.
\section{The forecast bound and its scope}\label{app:advice}

\paragraph{One distribution of inputs for a policy with feedback.}
Use one column $v$ for every complete answer path and every legal window $(i,i+\ell]$ on that path. Only instances already resolved at the root are excluded. Use one row per deterministic safe decision rule ignoring durations. A mixture induces a flow. Conversely one can implement the flow by pre-sampling a choice at every nonleaf, so the possible expected cut vectors are exactly the convex hull of the rows' cut vectors. Write $k_v$ for the expected internal cuts. By Theorem~\ref{th:flow} and finite minimax there is a probability vector $\lambda$ such that
\[
      \sum_v \lambda_v(1+k_v)\ge \rho_*
\]
for every feasible flow. This is the finite game to which we apply the weighted adversary of \citet[preprint, Definition 18 and Lemma 19]{predictiongames}. The argument works with any lower bound certified in this form.

For $L>1$, the reference vector is $u_j=L^j$. Test $v$ has duration vector
\[
 t^v_j=\begin{cases}
 L^j&j\le i,\\
 L^{i+1}&i<j\le i+\ell,\\
 1&j>i+\ell .
 \end{cases}
\]
Choose a column $w$ in the support. For every path and every test supply $\hat t=t^w$. Let $a$ be the total mass of columns with the same interval as $w$, regardless of path. On this set $H$ of columns the duration forecast is correct. This aggregation across paths relies on forecasting times alone. For $0<a<1$, a draw from $\lambda$ conditional on $H$ and one conditional on its complement, weighted by $a$ and $1-a$, recover the same mean payoff as $\lambda$. For $a=1$ use only the first draw. The policy on $u$ with this forecast induces a flow $k(L)$, since both vectors are shared by all paths. A deterministic policy conditional on its seed can reconstruct all time observations on $u$ from its successive boundaries. Thus even a policy using past times yields a row of the finite game for each seed.

Couple the reference run and test $v$ on its specified path. Their forecasts are identical. The underlying inputs agree through job $i+1$, so any common batch ending by then gives identical observations. A cut after job $j$ is fixed at the start of the batch containing $j$, at depth $s\le j-1$. For an internal cut, $s\le i+\ell-2\le i+1$. Induction over the common batches therefore preserves every internal cut indicator, even if the policy skips boundary $i$. With $M=L^{i+1}$, each batch meeting the window costs at least $M$. A legal benchmark buys the window intact with singletons elsewhere, at total cost at most $M(1+\epsilon_L)$, where
\[
 \epsilon_L=\frac1{L-1}+\frac{N(1+d)}{L}.
\]
This gives $1+k_v(L)\le (1+\epsilon_L)C$ on the exact columns and the bound with $R$ everywhere. Therefore
\[
    \rho_*\le (1+\epsilon_L)\{aC+(1-a)R\}.
\]
The finite tree fixes the error term uniformly. Neither continuity of the policy nor convergence of $k(L)$ is needed. The proof permits arbitrary prediction errors and unbounded durations. It does not address a known bound on prediction error. At larger caps a third internal decision can observe a changed duration.

\paragraph{Why seeing a long job need not reveal the window.}
In Section~\ref{sec:coupling} evaluate $a_j,b_j$ on the two \emph{reference} runs at the common forecast for $\mathcal A[7,9]$. Each test transfers only the cuts internal to its own interval. Other cuts may change. For example, after five singletons, tests $\mathcal A[5,7]$ and $\mathcal A[7,9]$ have revealed exactly the same times $L,\ldots,L^5$ and answers. Buying jobs six and seven together avoids a second cut in the first interval but forces a cut at seven in the second. The observation that distinguishes the tests arrives too late to make that choice. Applying the weighted count on the reference runs gives
\[
       (1+\epsilon_L)(2C+12R)\ge 14+12 .
\]
Appendix~\ref{app:repro} tests the distinction directly by allowing the policy to branch on observed times.

\paragraph{Certificates for the width classes.}
For any one of the following classes let $C,R$ bound a family of policies uniformly over that class. At cap three the finite witnesses give
\[
\begin{array}{c|c|c}
\text{MCC widths allowed}&\text{mass of exact tests}&\text{necessary inequality}\\\hline
1&1/3&C+2R\ge5\\
\le2&2/13&2C+11R\ge23\\
\le3&2/11&2C+9R\ge20\\
\le4&2/14&C+6R\ge13 .
\end{array}
\]
The rows give lower bounds, with no claim of maximal exact mass. The first row uses the three overlapping triples of Section~\ref{sec:structure}. The last two use the doubly weighted windows of Appendix~\ref{app:three-width} and Section~\ref{sec:coupling} respectively.

For two widths, on each of the four paths of Appendix~\ref{app:two-width}, take the triples starting at jobs $k,k+2$ and the pair starting at $k+4$. If $x_j$ denotes cut probability, their total internal count is
$x_k+x_{k+1}+x_{k+2}+x_{k+3}+x_{k+4}\ge x_k+2$
by the two compulsory pairs. Transfer each $x_k$ to path $D$ by shared histories. Add the legal triple starting at job nine on $D$. These thirteen windows have total expected count at least
$8+\sum_{j=7}^{12}x_j\ge10$
using the two disjoint three-position covers on $D$. The interval $[9,11]$ occurs on paths $A$ and $D$, giving two exact columns for the same time forecast. At cap two the two overlapping pairs on the balanced table similarly give $C+R\ge3$ for either metric.

Each displayed bound closes at its class robustness optimum, witnessed by a single finite instance. For macro-F1 at cap three the ratio two follows from a sequence of growing tables. The mass assigned to one exact test in that argument can vanish. The fixed-table result alone gives no equality for the class at $R=2$.

\begin{figure}[!ht]
\centering
\begin{minipage}[c]{0.60\linewidth}
\centering
\setlength{\unitlength}{1pt}
\begin{picture}(276,146)
\footnotesize
\put(41,27){\color{unread}\line(0,1){103}}
\put(41,127){\color{unread}\line(1,0){200}}
\put(41,68.42){\color{unread}\line(1,0){117.16}}
\put(158.16,27){\color{unread}\line(0,1){41.42}}
\put(241,27){\color{unread}\line(0,1){100}}
\put(41,27){\line(1,0){202}}
\put(35,127){\makebox(0,0)[r]{$1.500$}}
\put(35,68.42){\makebox(0,0)[r]{$1.207$}}
\put(35,27){\makebox(0,0)[r]{$1.000$}}
\put(41,17){\makebox(0,0){$1.5$}}
\put(158.16,17){\makebox(0,0){$1.793$}}
\put(241,17){\makebox(0,0){$2$}}
\put(141,3){\makebox(0,0){Robustness budget $r$}}
\put(41,140){\makebox(0,0)[l]{Consistency $C$ \ (lower is better)}}
\linethickness{0.9pt}
\multiput(158.16,68.42)(8.284,-4.142){10}{\rotatebox{-26.56505}{\rule[-0.42pt]{5.55pt}{0.84pt}}}
\put(158,42){\makebox(0,0)[r]{Window bound\ }}
\thicklines
\put(41,127){\color{query}\rotatebox{-26.56505}{\rule[-0.6pt]{130.99pt}{1.2pt}}}
\put(158.16,68.42){\color{query}\rule[-0.6pt]{82.84pt}{1.2pt}}
\put(41,127){\color{query}\circle*{4}}
\put(158.16,68.42){\color{query}\circle*{4}}
\put(241,68.42){\color{query}\circle*{4}}
\put(200,80){\makebox(0,0){\color{query}\textbf{Optimum}}}
\end{picture}
\end{minipage}\hfill
\begin{minipage}[c]{0.38\linewidth}
\caption{Exact tradeoff on the four-row table of Proposition~\ref{prop:four}. The window bound coincides with the optimum until $r=2-(\sqrt{2}-1)/2$. At $r=2$ it allows perfect agreement with hindsight, yet a policy with perfect duration forecasts must still choose its first batch without knowing the votes. Values on the axes are rounded.}
\label{fig:forecast}
\end{minipage}
\end{figure}
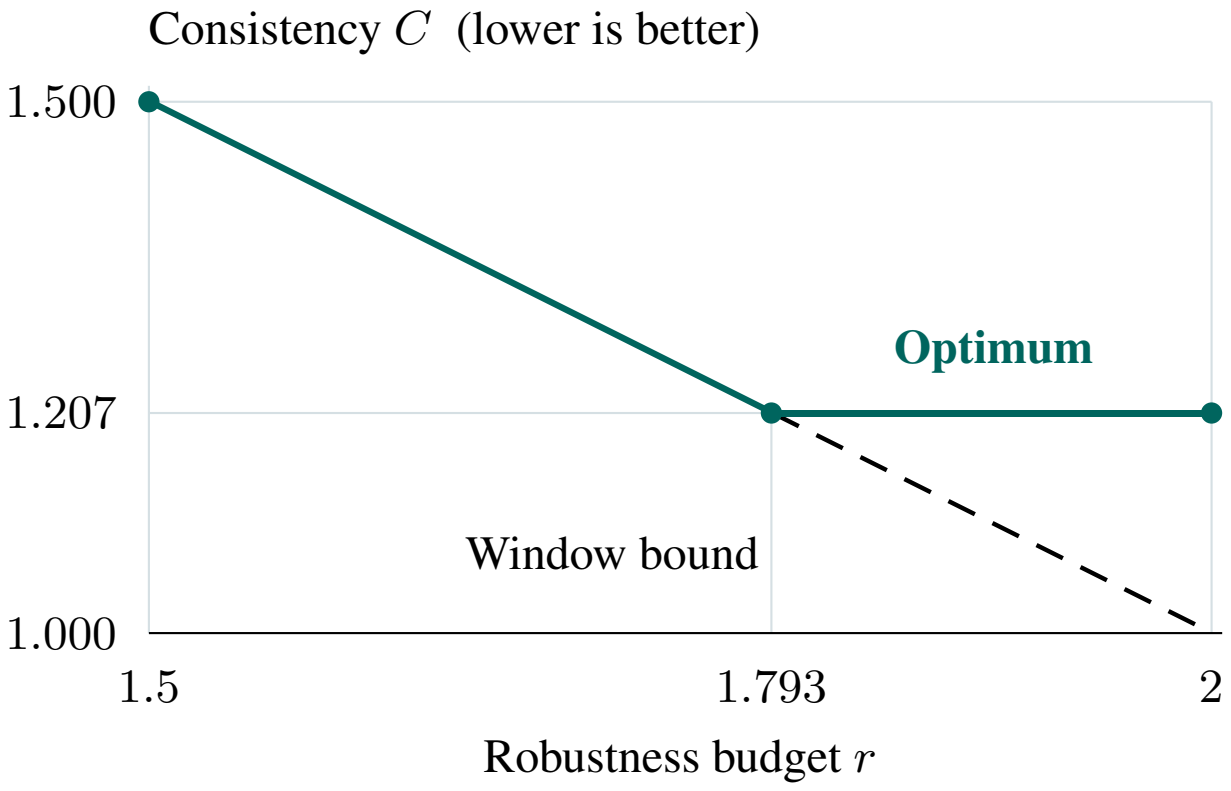

\paragraph{The entire tradeoff on four rows.}\label{app:four}
\begin{proof}[Proof of Proposition~\ref{prop:four}]
A vote names the classifier whose prediction agrees with the label. Equal predicted class counts make the majority of votes decisive for either metric. Three equal initial votes stop the comparison at three, and every other path ends at four. We have $q_0=3$, $q_1=2$, and $q_2$ is one if the first two votes agree and two otherwise. Add $d$ to each true and predicted duration, so a batch costs its largest shifted duration.

\emph{Necessary costs.}
For any one forecast let $z$ be the probability that the first request has length at most two. This probability is set before observing any vote or actual duration. On $AAAA$ with equal true times the ratio is at least $1+z$. On $ABAA$ let the last two times grow together with the first two fixed. A first triple separates the slow jobs, while the benchmark can buy two pairs. Thus $R\ge1+\max\{z,1-z\}$ for every forecast. This forces $r\ge3/2$ and $z\ge 2-r$. The equal-time test with a correct forecast now gives $C\ge1+2-r$.

Use the same correct forecast of shifted times $M(c,c,1,1)$ for both vote paths, with $c=\sqrt{2}-1$ and $M>d/c$. On $AAAA$ a first request of one or two costs $cM$ and leaves a job of cost $M$. On $ABAA$ a first triple costs $M$ and leaves another job of cost $M$, against $(1+c)M$ for two pairs. Hence
\[
 C\ge 1+\max\{zc,(1-z)(1-c)/(1+c)\}\ge1+c/2,
\]
since $(1-c)/(1+c)=c$.

\emph{Attainment.}
Mix two rules. One starts with three and takes the fourth job if necessary. The other starts with two and always takes the longest legal request thereafter. Use the second rule with probability $z$. Write $p$ for the larger of the first two shifted times, and $u,v$ for the last two. If the first votes agree, the rules cost $\max(p,u)$ and $p+u$, respectively, plus $v$ if a fourth job is needed. If they differ, the costs are
\[
 Y=\max(p,u)+v,\qquad Z=p+\max(u,v).
\]
Every legal partition refines at least one of these two schedules, so their minimum on each path is the benchmark. Each costs at most twice that minimum. Thus the relative excess of the mixture is at most $\max(z,1-z)$ even on a wrong forecast.

Before observing any answers, compute $p,u,v,Y,Z$ from the forecast. Set $z_0=0$ if $Y\le Z$. Otherwise $p<\min(u,v)$, and we set
\[
        c=p/u,\qquad z_0=\frac{1-c}{1+c^2}.
\]
For a correct forecast with $Y\le Z$ the first rule is optimal on every path. When $Y>Z$, the excess of the second rule on agreeing votes is at most $c$. On differing votes the excess of the first is
\[
 \frac{Y-Z}{Z}=\frac{\min(u,v)-p}{p+\max(u,v)}
       \le\frac{1-c}{1+c}.
\]
Thus $z_0$ balances the two upper bounds at $c(1-c)/(1+c^2)$. Its maximum over $0<c<1$ occurs at $\sqrt{2}-1$ and equals $(\sqrt{2}-1)/2$.

Finally clip $z_0$ to $[h,1-h]$ where $h=\max(0,2-r)$. This guarantees $R\le 2-h\le r$. On a path where clipping increases the probability of the costlier rule, that probability becomes $h$, so the relative excess is at most $h$. On other paths the excess cannot increase. This proves the formula with duration forecasts alone.

\emph{Why reweighting the earlier tests cannot give this result.}
Take any distribution $\mu$ over the columns of this table and any designated window $w$. Give every test the duration forecast $t^w$. Write $H_w$ for all columns with the same physical interval as $w$ and $a=\mu(H_w)$. The per-window coupling above gives
\[
 aC+(1-a)R\ \ge\ V(\mu), \qquad
 V(\mu)=\min_{k}\sum_v\mu_v(1+k_v),
\]
where $k$ ranges over feasible expected cut vectors. On $ABAA$ the legal windows $[1,3]$ and $[3,4]$ overlap. At least one must be split. With equal weights and the first designated, $C+R\ge3$. Together with $C\ge1$, this gives $C\ge1+h$ at budget $r$.

Conversely, for each designated interval separately, mix the same two rules with $z=1-h$ for $[3,4]$ and $z=h$ otherwise. Apart from singletons, the only legal intervals are $[1,2],[1,3],[2,3],[3,4]$. The first rule has cut counts $(0,0,0,1)$ on them, the second $(0,1,1,0)$ whenever legal. Thus $k_v\le h$ on $H_w$ and $k_v\le1-h$ elsewhere. It follows that $V(\mu)\le a(1+h)+(1-a)(2-h)$ for every $\mu,w$. All these inequalities admit $C=1+h$ and $R=2-h\le r$. Their strongest lower bound falls strictly short when $r>2-(\sqrt{2}-1)/2$. The two levels of duration in the common correct forecast supply the missing constraint (Figure~\ref{fig:forecast}).
\end{proof}

\section{A forecast policy for every stopping rule}\label{app:growth}

We prove Theorem~\ref{th:growth} in the ordered model. Delays may be any fixed $d\ge0$. Work with effective times $d+t_j$ and their forecasts $d+\hat t_j$. A segment costs the maximum effective time in it. Put $l=1/4$ and $h=e/4$, where $e$ is the base of natural logarithms. Draw one $U$ uniformly on $(0,1)$ and use the same threshold $A=\min(h,l/U)$ throughout. At each reached prefix of length $i$, start with job $i+1$ and scan up to $Q_i\le i+3$. End the batch immediately before the first job with predicted effective time strictly greater than the running predicted maximum divided by $A$. If no such job occurs, take the whole permitted batch. The endpoint is fixed before any reply to that request. The rule always progresses and respects the original stopping position for every seed.

Thresholds also appear in adaptive speculative decoding \citep{specdec}. There the test concerns the chance of a rejection, and a verified suffix can be discarded. Here the threshold compares durations, and every requested job must be necessary on every continuation.

\paragraph{The law.}
This is a scaled truncated equal-revenue distribution \citep[Example 5.8]{equalrev}. It has density $l/a^2$ on $(l,h)$ and an atom of mass $l/h$ at $h$. In particular
\[
 \Pr(A>u)=\begin{cases}\min(1,l/u)&0<u<h,\\0&u\ge h,\end{cases}
 \qquad
 \EE A=l+l\log(h/l)=1/2,\qquad
 \EE A^2=2lh-l^2 .
\]
Strict comparison matters at the atom. One reason for this law is the need to control $u\Pr(A>u)$ while keeping the mean large. For any threshold in $(0,h]$, if $L=\sup_{u>0}u\Pr(A>u)$, integrating its tail yields $\EE A\le L(1+\log(h/L))$. Our choice attains this bound at $L=l$. The identity $\log(h/l)=1$ uses the exact parameters. For numerical inequalities only, we use $2/3<e/4<17/25$.

\paragraph{Charging increments.}
Charge each job the increase it causes in the running maximum of actual effective times in its batch, starting from zero. These increments telescope to the service cost including delay. Each charge is at most that job's own effective time. Since a legal hindsight segment has at most three jobs, $R\le3$ for every legal policy. Where a triple is legal, this rule alone can approach three. Forecast growth by a factor strictly greater than four forces singletons, and only that triple need be arbitrarily slow.

Now assume exact forecasts. Fix a hindsight partition independently of $A$. Within each of its segments divide all effective times, including those of any earlier jobs used in the comparison, by that segment's maximum. Write $E$ for the normalized charge to this segment minus one. We prove $\EE E\le3/4$. The pointwise inequalities below hold for each realization $a$ of $A$. In particular, they allow the history of batch endpoints to depend on $a$.

A policy batch that starts inside the segment can end strictly before its last job only because of the threshold test. Indeed $Q$ is nondecreasing. For a singleton $E\le0$. For a pair, a split after starting at its first job requires that job to cost less than $a$ times the second. If instead a batch enters from the left, it already has a maximum at least $a$ times the first job's cost. When both jobs are together their combined charge is at most one. Hence $E\le\max(a,1-a)\le3/4$.

\subsection{A triple can be entered from the previous segment}
Let $(w,u,v)$ be its normalized times, with maximum one. Write $I=\ind\{u<a\}$. A batch entering from the left can take at most two jobs here by the cap.

\begin{itemize}
\item If the policy starts a batch on $w$, a first cut after one job requires $w<au$, and a second cut requires $u<av\le a$. Then $E\le w+uI$. A first cut after two jobs requires $\max(w,u)<av$ and gives $E\le\max(w,u)$. With no interior cut, $E\le0$.
\item If a batch enters from the left and takes only $w$ within this triple, its prior maximum is at least $aw$. The other jobs can split only if $u<av$. Hence $E\le(1-a)w+uI$.
\item If that batch takes $w,u$, its prior maximum $M$ satisfies $M\ge aw$ and $\max(M,w)\ge au$. Its charge on those jobs bounds $E$ above by $(\max(w,u)-M)_+$.
\end{itemize}

The choice between these cases depends on the threshold. We now group triples by their fixed times alone.

\paragraph{Case $w\ge u$.}
A batch starting on $w$ cannot cut immediately. A cut after two requires $w<a$. Combining the three cases gives
\[
 E\le (1-a)w+uI+(hw-u)_+\,\ind\{a>w\}.
\]
Indeed when $w<a$, also $u<a$ and the right side is at least $(1-a)w+hw\ge w$. When $w\ge h$, the last term vanishes and the expectation is at most $w/2+l\le3/4$. For $w<h$, put $P=\Pr(A>w)$, so $P\ge l$ and $wP\le l$. The expectation of the last two terms is bounded by
\[
 \min(u,l)+(hw-u)_+P\le l+hl-l^2.
\]
For $hw>u$ use $\min(u,l)-uP\le l(1-P)$ and $hwP\le hl$. Otherwise the bound follows from the first term alone. Thus $\EE E\le h/2+l+hl-l^2\le3/4$.

\paragraph{Case $w<u$.}
Set $b'=w/u$ and define
\[
 f(a,b')=\begin{cases}
 1-ab'&a\le b',\\
 \max(1-a,b')&a>b'.
 \end{cases}
\]
Then $E\le u(f(a,b')+I)$. If $a\le b'$, a batch starting on $w$ cannot split after one job and a cut after two requires $u<a$. For entry covering just $w$, use $(1-a)b'\le1-ab'$. For entry covering two jobs, use $M\ge aw$. If $a>b'$, a start on $w$ cuts after one and charges excess at most $ub'+uI$. Entry covering one job is no worse. Entry covering two now requires $M\ge au$, since $w<au$.

We claim $\EE f(A,b')\le 1-\EE A^2$. For $b'\le1/2$ or $b'\ge h$, this holds pointwise with $1-a^2$ on the right. When $a\le b'$ use $ab'\ge a^2$. In the remaining case $a>b'$ and $b'\le1/2$, use $a^2<1/2$.
For $1/2<b'<h$, the upper branch $a>b'$ gives $f=b'$. Including the atom, direct integration gives
\[
 \EE f(A,b')=1+l-\frac{l}{b'}-lb'\log(b'/l).
\]
This increases with $b'$ since $1/(b')^2-1-\log(b'/l)>0$. Its left limit at $h$ is $1+l-l/h-lh\le1-2lh+l^2$, using $1/h-h\ge1-l$. This proves the claim. In particular $\EE f(A,b')\le35/48$. If $u\ge h$, then $I=0$. Otherwise
\[
 \EE E\le h(35/48)+l<3/4 .
\]
Summing the expected charges after restoring each segment's scale proves $C\le7/4$.

\subsection{The remaining cost of not knowing the labels}\label{app:fifteen}
On the fifteen-row table of Section~\ref{sec:coupling} consider the paths
\[
 \mathtt{111110010010010}\qquad\text{and}\qquad\mathtt{111111110010010}.
\]
Write $G_i$ for the signed sum of the first $i$ contributions $w_j(y_j)$ from Section~\ref{sec:structure} and $B_i$ for the sum of the remaining magnitudes. A strict winner is forced exactly when $|G_i|>B_i$. Direct substitution with $P=4,P'=8$ gives the following strict bounds. They can be checked using $6.6332<\sqrt{44}<6.6333$ and $7.4833<\sqrt{56}<7.4834$.
\begin{itemize}
\item From the common prefix of length four, even the largest $|G_6|$ is below $6.42$, while $B_6>10.18$. Hence $q_4=3$. On the first path $|G_7|>9.13$ and $B_7<7.46$, so $\tau=7$.
\item On the second path $|G_{14}|<1.31$ and $B_{14}>1.53$, so $\tau=15$. From its prefix of length six, the largest $|G_8|$ is below $5.23$ and $B_8>5.92$, giving $q_6=3$.
\end{itemize}
 Give both the same accurate forecast with effective times $M(c,c,1,1)$ on jobs 5--8, where $c=\sqrt2-1$ and $M>d/c$. All other effective times are fixed above $d$.

The event that jobs 5--7 form one batch is determined by the seed and observations through job four. Its probability $1-z$ is therefore common, even if the policy skips depth four. On the first path, splitting these jobs costs at least $(1+c)M$, against at most $M+O(1)$ for hindsight. On the second, taking the triple costs at least $2M$ including job eight, against at most $(1+c)M+O(1)$ by two pairs. Every run costs at least the hindsight optimum. Thus the worse ratio is at least
\[
 1+\max\{zc,(1-z)(1-c)/(1+c)\}-o(1)\ge1+c/2-o(1).
\]
Let $M$ grow. The probability may vary with $M$. Consequently the best consistency without a robustness restriction on this one table lies between $1+(\sqrt2-1)/2$ and $7/4$. At optimal robustness it is exactly $13/7$.
\section{The request cost of a time guarantee on each path}\label{pathprice:app}

Fix a label path in the supplied order, let $n=\tau>0$ and take $b=3$.
Write $Q_i=i+q_i\le n$ for $0\le i<n$.
The policy may use past answers and times.
Fix any forecasts under which every positive duration vector is possible.
We count a cut at the end of each request, including $n$.

For $0\le\delta\le1$, let $D(q,\delta)$ be the minimum of $F_n$ subject to
\begin{equation}\label{pathprice:lp}
\begin{aligned}
 &F_0=0,\qquad 0\le F_j-F_{j-1}\le1\quad(1\le j\le n),\qquad F_n-F_{n-1}=1,\\
 &F_{Q_i}\ge F_i+1,\qquad F_{Q_i-1}\le F_i+1-\delta\quad(0\le i<n).
\end{aligned}
\end{equation}

\begin{thm}[Request count with duration feedback]\label{pathprice:thm}
If a safe policy has time ratio at most $2-\delta$ for all durations on this path, then
\eqref{pathprice:lp} is feasible. For \emph{every} duration vector its expected request count is at least $D(q,\delta)$.
If the entire permission sequence is given in advance, with both schedules still subject to the original $Q_i$, a feasible system admits a policy attaining this count and time guarantee for all durations.
\end{thm}
\begin{proof}
A batch containing job $i+1$ starts at some depth $a\le i$ and ends by $Q_a\le Q_i$.
Thus there is a cut in $(i,Q_i]$ on every run.
For feasibility use the reference times $L^j$ from Appendix~\ref{app:causal-flow}.
Let $F_j$ count expected cuts through $j$.
The covering property gives $F_{Q_i}\ge F_i+1$.
The coupled tests there bound expected internal cuts in each $(i,Q_i]$ by $1-\delta+o(1)$ as $L$ grows, since at most two cut positions are internal.
A convergent subsequence gives a feasible $F$.

Conversely, given the permissions and a minimizing $F$, draw $U$ uniformly on $[0,1)$.
Cut at $j$ if $(F_{j-1},F_j]$ contains a point of $\mathbb Z+U$.
Each increment is at most one and equals the cut probability.
Every interval $(i,Q_i]$ has a cut, so the next request from each boundary ends legally.
The terminal cut is certain.
Every legal window has at most $1-\delta$ expected internal cuts, by monotonicity of $F$ and \eqref{pathprice:lp}.
Lemma~\ref{lem:fixed} gives the time guarantee.

\hd{What survives on an arbitrary time vector.}
Fix actual durations and write $G_j$ for expected cuts through $j$ on this input.
Any legal window lies entirely in one batch with probability at least $\delta$.
Indeed, change all durations in that window to $M$, leaving all other inputs fixed.
The batch covering its first job is committed before any duration in the window is seen, so containment is unchanged under coupled seeds.
With split probability $s$ the expected cost is at least $(1+s)M$.
Hindsight can buy the window intact and all other jobs singly for $M+O(1)$.
Letting $M$ grow gives $s\le1-\delta$.

For a pair, a split equals one internal cut. A triple can have two internal cuts, so this argument alone does not give its internal-cut inequality for $G$.
But containment of a triple requires that very batch.
Thus whenever $q_i=3$,
\[
 G_i-G_{i-1}\ge\delta\quad(i>0),\qquad
 G_{i+3}-G_{i+2}\ge\delta .
\]
Add these inequalities to \eqref{pathprice:lp} for $F$. For $i>0$, $Q_{i-1}\le i+2$ implies $F_{i-1}+1\le F_{i+2}\le F_i+1-\delta$, proving the first inequality. Subtracting the same upper bound on $F_{i+2}$ from $F_{i+3}\ge F_i+1$ gives the second, including at $i=0$. Thus every feasible $F$ already satisfies both where applicable.
The vector $G$ satisfies the augmented system with just the triple internal-cut inequalities removed.

\hd{Why the terminal minimum survives this deletion.}
Represent $F_v\ge F_u+w$ by an edge $u\to v$ of weight $w$.
All vertices are reachable from zero. Feasibility excludes positive cycles, so maximum path weights from zero give the componentwise least feasible potentials.
Take a maximum-weight simple path from zero to $n$.
A deleted edge is $i+2\to i$ of weight $\delta-1$, necessarily with $i>0$ on this path.
If it follows $i-1\to i+2$, that jump is a covering edge with $Q_{i-1}=i+2$ and weight one. Replace both edges by $i-1\to i$ of weight $\delta$.
Otherwise the path has visited $i+1$ already.
Indeed, avoiding both $i$ and $i+1$, the first crossing into $[i+2,n]$ would have required the jump $i-1\to i+2$, since forward jumps are at most three.
Now the next step from $i$ must be $i\to i+3$.
A step to the left could never get past the three visited vertices $i,i+1,i+2$.
Replace $i+2\to i\to i+3$ by $i+2\to i+3$ of weight $\delta$.
Each replacement preserves weight and simplicity.
Repeating gives a path of the same weight without deleted edges, whence $G_n\ge D(q,\delta)$.
\end{proof}

For fixed rational $\delta=a/m$, scaling by $m$ makes the edge weights integral, so $m$ equally likely shifts suffice.
The minimum takes $O(n)$ arithmetic operations. Eliminate the rightmost vertex at each step, adding the best two-edge shortcut through it between each ordered pair of remaining neighbors. A positive loop certifies infeasibility.
The remaining neighbors lie within three positions, so the bandwidth stays at most three.
Reinsert vertices in increasing order, assigning each the largest incoming lower bound from earlier vertices. The shortcuts enforce all outgoing bounds to earlier vertices.
This computes a pathwise benchmark. A policy on the whole label tree must also reconcile incompatible futures.

\begin{prop}[A linear request penalty]\label{pathprice:family}
For every integer $k\ge1$ a binary MCC table with $27k$ rows and two widths has a path on which greedy makes $9k$ requests.
For $0\le\delta\le1/3$, a policy guaranteeing $2-\delta$ uses at least $9k+(2k+1)\delta$ requests in expectation on that path for every duration vector.
With permissions announced the bound is exact for $0\le\delta\le1/3$.
\end{prop}
\begin{proof}
Use $9k$ rows each of types $00,11,10$. Call the first two types light ($L$) and the third heavy ($H$).
The predicted zero counts $9k$ and $18k$ give equal normalizers.
The additive MCC formula of Section~\ref{sec:structure} gives votes of weight one for $L$ and two for $H$ after a common rescaling.
Truth zero votes positively on $L$ and negatively on $H$.
A side wins strictly once its weight exceeds $18k$.
Use the row word
\[
 L^{12k}H^{3k}(LHHHLL)^{2k-1}LHHLLH ,
\]
taking the first $9k$ light rows as $00$.
The first three votes are negative, the rest of the initial $15k$ positive.
All later votes are negative except the first of the final six.

After $15k$ jobs the positive and negative totals are $18k-3$ and $3$.
Each ordinary cycle adds nine negative units. The final cycle starts with deficits $(3,6)$ from a tie and reaches $(2,0)$ before the final heavy job, so $n=27k$.
To force a verdict, upcoming weight must strictly exceed the nearer deficit.
Before the cycles the next two weights sum to at most four and the nearer deficit is at least five.
In ordinary cycles the nearer deficit is three and the next two weights sum successively to $3,4,4,3,2,2$.
In the final cycle the nearer deficits are $3,2,2,2,1,0$.
Hence the permission word is
\[
 3^{15k}(322333)^{2k-1}322321 ,
\]
where exponents indicate repetition. Greedy always takes triples.

Let $x_j$ be the probability of cutting at $j$ on any fixed durations.
Each disjoint group $\{c-1,c,c+1\}$ centered at $c=3,6,\ldots,n-3$ contains a cut.
At the $2k$ special centers $c=15k+6r+3$, $0\le r<2k$, permissions $q_{c-2}=q_{c-1}=2$ give
\[
 x_{c-1}+x_c\ge1,\qquad x_c+x_{c+1}\ge1,\qquad x_c\le1-\delta .
\]
The last bound uses containment of the pair starting at job $c$.
These groups each contribute at least $1+\delta$.
Outside the groups $x_n=1$ and $x_1\ge\delta$ since $q_1=3$.
Summing proves the bound.

For attainment set $x_n=1$, $x_{n-1}=0$, $x_c=1-\delta$ at special centers, $x_j=1-2\delta$ at the other positive multiples of three below $n$, and $x_j=\delta$ elsewhere.
Every required triple contains a multiple of three and two further masses at least $\delta$, except the last triple which includes $n$.
Every required pair contains a special center and a neighbor, or includes $n$.
No triple has a special center internally, so its two internal masses sum to at most $\max(2\delta,1-\delta)=1-\delta$.
Pair interiors also obey this bound.
The cumulative sums satisfy \eqref{pathprice:lp} and end at $9k+(2k+1)\delta$, so Theorem~\ref{pathprice:thm} applies.
\end{proof}

\paragraph{A shorter example without permission increases from two to three.}
Suppose $q_i=\min(3,n-i)$ on a path of length $n=3k$, $k\ge2$, and the table admits no $2\to3$ transition on any path. Then $k+2\delta$ is the exact minimum expected number of requests on the specified path, for every duration vector and $0\le\delta\le1/3$, even under a table-wide time guarantee of $2-\delta$.
Indeed $q_1=q_2=3$ forces each of the first two boundaries to have cut probability at least $\delta$ by containment. A run cutting at either position needs at least $k+1$ requests. If it cuts at both it starts with two singletons and needs at least $k+2$. For attainment choose grid residues $0,1,2$ with probabilities $1-2\delta,\delta,\delta$. In the absence of a transition, a shift cuts any legal window at most once by the proof of Proposition~\ref{prop:grid}. The shift through its start covers it intact and has probability at least $\delta$. On this path the shifts need $k,k+1,k+1$ requests respectively.
\section{Forecast-guided batches with the original benchmark}\label{app:forecastpolicy}

Consider the additive signs with at most four widths in Appendix~\ref{app:analytic-seven}.
Use its seven equiprobable seeds, taking the lexicographically first feasible successor count
vector as the analytic reference. Let $\hat t_j=p_j$ be the forecast of job $j$'s duration, supplied
before any answers. All guarantees use the same original order for $T^*$ and $\tau$.

\begin{prop}\label{prop:forecastpolicy}
The ordered policy below satisfies the original contract. The regrouping policy
also purchases exactly the original first $\tau$ jobs, with permission to change their
execution order within a specified block. Both have expected time at most
$(13/7)T^*$ for arbitrary forecasts and fixed $d\ge0$. On each answer path,
their expected service costs evaluated at $p$ with $d=0$ satisfy
\[
 \widehat T_{\rm regrouping}\le \widehat T_{\rm ordered}
                   \le \widehat T_{\rm reference}.
\]
\end{prop}
Corollary~\ref{th:advice} applies to the ordered policy. Regrouping changes the set of admissible actions, so that lower bound need not apply to it.

\paragraph{Checking a schedule against the original order.}
Fix answers and forecasts. Suppose decisions ignore actual durations and each seed
partitions the original terminal set. Write $H_s(I)$ for the number of batches of
seed $s$ meeting legal original window $I$. Even for nonconsecutive batches,
\[
 \sup_{t>0}\frac{\EE_s T_s(t)}{T^*(t)}=\max_{I}\EE_s H_s(I).
\]
Indeed, split each batch by its intersections with the optimal original windows.
Charging each nonempty piece its own delay plus maximum covers the cost, and no
piece costs more than its containing window. Conversely, assign time $M$ to the
jobs of a maximizing window and one elsewhere, keeping the forecasts fixed.
Every batch meeting it costs at least $M$, and the comparator can buy it intact,
using singletons elsewhere. Let $M$ grow. Thus the seven seeds must meet each
window at most thirteen times in total. For an ordered policy this gives the
six internal cuts of Appendix~\ref{app:analytic-seven}.

\paragraph{Ordered policy.}
At virtual prefix $h$ of depth $i$ let $L=\max(0,T(h)-i-2)$. When $L=0$ take a
single reference transition. Otherwise, every depth $j=i,\ldots,i+L-1$ permits
three jobs whatever the intervening answers, since $j+3\le T(h)$. Compute the
reference transitions for these $L$ depths. They leave the rank-pair set unchanged.
For this stretch optimize over the 36 nonnegative integer triples of counts summing
to seven, with both endpoint triples fixed to the reference. An arc from $(x,y,z)$
to $(u,v,w)$ sends $u-y,v-z,w$ seeds to lengths one, two and three. Require these
numbers to be nonnegative. Require $x+u\le6$ if the preceding permission was
three, and $x\le6$ if it was two. Minimize the sum of arc costs
\[
 (u-y)p_{j+1}+(v-z)\max_{1\le k\le2}p_{j+k}
                         +w\max_{1\le k\le3}p_{j+k}.
\]
Break ties by fewer requests, retaining the reference on a double tie.
A layered shortest path suffices. All outgoing requests, including those crossing
the segment end, are charged at their starts. The reference is feasible. Restoring
all three counts allows the next segment to use the reference continuation,
including the outstanding constraint on its first transition. Thus every original
window respects the cut bound.

\paragraph{Regrouping policy.}
For $L\ge15$ also consider a second candidate. In the same graph route six steps to
$U=(3,2,2)$, stay there for $m=3\lfloor(L-12)/3\rfloor$ steps, then use the last
$L-6-m$ steps to reach the reference endpoint. Optimize each connecting path as
above. To check existence, let $R_a(S)$ be all successors of states in $S$ by
the arc test with preceding permission $a$, taking $a=1$ at a reset.
Entry pairs $(a,s)$ lie among $(1,(7,0,0))$, $(2,(x,7-x,0))$ for $2\le x\le6$,
and $(3,(x,7-x-z,z))$ for $1\le x,z\le5$ with $x+z\le7$.
The pair case uses eligibility of the next triple, giving $x\ge F_3\ge2$.
After two reference triples all coordinates are positive since the previous
$z$ feeds the new second coordinate. The following small enumeration uses
only the arc inequalities above. For $r=1,2,3,4,5$, the counts of the 25 entries
with $U\notin R_3^{r-1}(R_a(\{s\}))$ are $18,12,7,2,0$.
The counts of the 15 positive endpoints missing from $R_3^r(\{U\})$ are
$10,7,2,1,0$. The self-loop at $U$ supplies extra steps.

Each loop transition sends one seed one step and two seeds three steps.
Reserve the same seed for all $m$ singletons. It is available again at every step.
On this seed alone, group those jobs in descending order of $p_j$ into triples.
The $k$th largest triple maximum is at least the $(3k-2)$th largest forecast,
so sorting minimizes this part of the predicted cost. Merging singleton batches
cannot increase any $H_s(I)$. Compare the resulting candidate with the ordered
one by predicted cost, then requests, preferring ordered on a double tie.
This preserves the intersection bound against the original comparator.

\paragraph{Online implementation.}
Every rearranged block ends by $i+L<T(h)$. A strict verdict inside the block
would persist on the full set at its end, contradicting $T(h)$ because the set
there is the original prefix. All moves of the regrouped seed are committed before
reading any block answers. The seed reaches both ends of the block exactly.
Outside such blocks, a sampled seed reconstructs skipped virtual decisions from
answers already received, processing them in original order. A stretch started
at a skipped prefix can be computed then, since its plan depends only on the
prefix at its start. Only seeds at the current boundary are reassigned. The counts
of later commitments suffice at joins, since the reference uses no seed identity
in choosing counts. This proves causality and preserves the terminal set.
The ordered computation takes $O(N)$ word operations and storage at fixed
precision. The scan for $T(h)$ visits at most $L+2$ jobs per stretch.
Regrouping adds $O(N\log N)$ comparisons.

\paragraph{Forecast error.}
The predicted inequalities in Proposition~\ref{prop:forecastpolicy} follow by summing
the comparisons on segments with identical endpoint states. For any two resulting
plans $S,V$ on the same paid set and $d=0$,
\[
 \EE T_S(t)-\EE T_V(t)
 \le \widehat T_S-\widehat T_V+\sum_{j\le\tau}|t_j-p_j|.
\]
For each partition the increase in service over its forecast is bounded by
the sum of positive errors, and the decrease by the absolute sum of negative
errors. Subtract and average. In particular exact forecasts give a pathwise
comparison in expectation with the reference. A later change in the per-request
charge can reverse the gain.

\paragraph{A gain that disappears at unit delay.}\label{ex:forecasttrade}
Take six repetitions of predictions $(01,10)$, with every vote for $A$.
The first strict verdict is at seven. Only jobs three and four take time three,
all others take one, and forecasts are exact. Writing successive batch lengths
as digits, the reference uses $133,232$ and five copies of $331$.
An optimal ordered choice uses $133,232,331$ and four copies of $1321$.
Both restore $(1,5,1)$ at depth five and satisfy the six-cut test.
To see optimality, at least one seed starts with a triple, separating the two
long jobs. If $c$ seeds separate them, total service equals the request
count plus $14+2c$. Of five seeds committed to depth six at the join, each
that keeps the long jobs together needs at least four requests to finish.
Thus at least $21+5-c$ requests are needed and service is at least $40+c\ge41$.
The reference and ordered expected costs including delay are respectively
$(45+21d)/7$ and $(41+25d)/7$. At $d=1$ they coincide.
\section{Known costs and bounded durations}\label{app:finite}

\paragraph{Parallel batching.}
With given processing times and common due date zero, the fixed-sequence recurrence of \citet[Section 3.1]{cabobatch} minimizes the sum of batch maxima. Our hindsight problem also restricts each endpoint by the answers. Online-list batching reveals each processing time upon assignment and can allow placement in an existing batch \citep{paulusbatch}. In our model a request buys a contiguous block before revealing any of its processing times.

\paragraph{A known path.}
Even with delay and answer-dependent endpoints, the hindsight problem can be represented as a sum-of-max partition with a knapsack constraint \citep{maxpartition}. For each $1\le j\le\tau$, let $L_j=\min\{i<j:Q_i\ge j\}$. The $L_j$ are nondecreasing. Take $P_0=0$, and choose $P_j$ strictly between $\max(P_{j-1},1+P_{L_j-1})$ and $1+P_{L_j}$, dropping the second lower bound for $L_j=0$. The interval is nonempty by induction, since $P_{j-1}<1+P_{L_{j-1}}\le1+P_{L_j}$ for $j>1$. With weights $P_j-P_{j-1}$ and unit capacity, $(i,j]$ is feasible exactly when $i\ge L_j$. Its cost is the largest $d+t_s$ in the interval. This is a representation for a known path. The weights may require growing precision and are unavailable to the online policy.

\paragraph{A bounded spread.}
Suppose $\max_j t_j/\min_j t_j\le B$ for $B\ge1$. At cap three the optimal deterministic class ratio for each score is $2B/(B+1)$. To see this, divide all effective times $t_j+d$ by their minimum. They lie in $[1,B]$. For an optimal partition of cost $T$ with $m$ batches, greedy uses at most $m$, hence pays at most $Bm$. Subtract one from each effective time and apply the greedy two-piece argument to these nonnegative residuals with the same comparator. Restoring the unit baseline gives cost at most $m+2(T-m)$. Thus the ratio is at most
\[
 \min\{Bm/T,2-m/T\}\le 2B/(B+1).
\]

For the matching example use the balanced four-row table of Proposition~\ref{prop:four} without forecasts. Write $z$ for the probability of starting with at most two jobs. On votes $AAAA$ with equal durations the ratio is at least $1+z$. On votes $ABAA$ and raw durations proportional to $(1,1,B,B)$ a first triple costs $2B$ in the limit of large scale, against $1+B$ for two pairs in the same units. The first decision cannot depend on these hidden times, so the larger ratio is at least
\[
 1+\max\{z,(1-z)(B-1)/(B+1)\}.
\]
For deterministic policies $z\in\{0,1\}$ and the bound is at least $2B/(B+1)$. Minimizing over $z$ yields the randomized lower bound $1+(B-1)/(2B)$. On this particular table the two rules from Appendix~\ref{app:four} with $z=(B-1)/(2B)$ attain it. The two-first rule is at most twice the three-first rule. When the three-first rule loses, its relative excess is at most $(B-1)/(B+1)$ by the formula for $(Y-Z)/Z$. The full randomized class values at bounded spread are not determined by these calculations.
\section{Data and scope of the validation}\label{app:data}
We used locally timestamped specifications for the data sources and comparison. We did not preregister externally. Earlier timing records used in developing the table were excluded. The main order sorts the SHA-256 digests of UTF-8 strings \textsf{v11|0|ID}, using each exported row identifier as ID, before stably moving disagreements to the front. Salts 1 through 5 vary within-group order. An additional control omits this stable partition at salt 0. The seven orders within a source share labels, predictions and, where available, paired times.

\begin{table}[t]
\caption{Decisions on the primary order. $N$ is test size, $\tau_F$ and $\tau_M$ are labels needed under macro-F1 and MCC. The last two columns give greedy and expected seven-seed requests for MCC. Stars mark opposite winners. FiRA is exploratory.}
\label{tab:labels}
\centering
\begin{tabular}{lrrrrr}
\toprule
Source&$N$&$\tau_F$&$\tau_M$&Greedy&Seven\\
\midrule
Churn&787&59&365&122&122.29\\
Credit&250&19&19&7&7.43\\
Rice&952&22&26&11&11.71\\
Shoppers&1000&23&546&183&183.71\\
Chess&512&145&172&58&59.00\\
Lexical$^*$&512&29&470&157&157.14\\
PISA$^*$&512&280&480&161&161.57\\
\midrule
FiRA&512&97&212&76&76.71\\
\bottomrule
\end{tabular}
\end{table}

\hd{Untimed classification.}
We fitted logistic regression and a 301-tree random forest on four UCI datasets \citep{v11rice,v11cinar,v11churn,v11credit,v11shoppers}. Identical raw feature vectors were grouped, then whole groups held out by hash up to one quarter of the source or 1,000 rows. There were 2,989 test rows, with no shared feature vector between fitting and test for a given source. Disagreement counts were 78, 28, 26 and 23 in Table~\ref{tab:labels} order. On Shoppers both models predicted a purchase together on only two rows. We make no population claim from this sample and assign no annotation times to these tasks.

\hd{Timed prediction.}
We held out participants by hash, trained on the others, then selected 512 held-out trials per study by a second hash. Features used stimulus and task information available before the response, including item number and pre-existing skill group for chess. We used categorical naive Bayes with uniform class priors and add-one smoothing, and a depth-two classification tree using inverse class frequencies and weighted Gini splits. There was no test tuning. The target was whether a particular archived response was incorrect. Participant sets were disjoint within each split. Items in the Chess, Lexical and PISA test panels also occurred in training. The number of shared stimuli and the repeated trials mean that individual rows are not independent replicates.

\begin{table}[ht]
\caption{Timed sources. The first five rows predict human errors. FiRA predicts an individual annotation. The last column gives disagreements among 512 test rows.}
\centering
\begin{tabular}{lrrrlr}
\toprule
Panel & Training trials & Test people or IDs & Positive & Source & Disagree\\
\midrule
Chess &6,840&85&281&\citet{chess2005}&184\\
Lexical &5,006&8&26&\citet{freeman2010}&30\\
PISA &4,008&161&228&\citet{pisaRT}&118\\
Stroop &154,952&204&23&\citet{lin2020}&0\\
Motion &10,737&6&55&\citet{motion2008}&0\\
\midrule
FiRA &15,970&83&57&\citet{fira2020}&141\\
\bottomrule
\end{tabular}
\end{table}

In Chess, 120 invalid scores were excluded and 45 retained test trials hit 30 seconds. The Lexical task excludes 5,864 naming trials. PISA uses a Canadian mathematics booklet with partial credit counted as an error and page time as the duration. Stroop excludes 14,383 missing accuracy records. Stroop and Motion produced identical predictions on every test row and hence free ties. We retain both in the census and exclude them from ratios with zero denominators.

\hd{Additional annotation task.}
We sought FiRA separately for its direct relevance to labeling. A separate protocol fixed the query split, features and binary conversion before fitting. After excluding probes and unavailable text, one recorded judgment per query--snippet pair was chosen by identifier hash. The target is grade two or three, which requires span selection. The associated annotation time can therefore depend on the label. We fit the same two categorical models on 29 queries using token overlap, snippet length, position and phrase matching. We select 512 rows on 14 held-out queries. All 83 test annotator IDs occur in training, and four test rows share base documents with training. We retain 29 test times at 120 seconds and one below one second. Our subject is the individual label, not a consensus judgment or a system ranking on TREC.

\hd{Order checks.}
Seven beat greedy on seven of the fifteen additional timed permutations and lost on eight, with a median time change of $+0.013\%$. Without moving disagreements first, Seven was faster on one of the three panels. The three primary common-delay sensitivity charges were 12.8165, 1.0935 and 95.152 seconds per request, respectively. We computed durations as integer microseconds, doubling them to represent half-unit medians. Neither the observed differences nor the guarantees include computation. In one local run, constructing the frozen table took 1.48 seconds. A single-seed streaming replay took a median of 16.7 milliseconds across 49 nontrivial source-order pairs, excluding table setup and rank construction. These machine-specific diagnostics do not measure a production system.

\begin{table}[ht]
\caption{Post-hoc order check. The middle column gives one prefix depth with a $2\to3$ transition under constructed labels on exactly the original prediction sequence. The other two columns use recorded labels. Sorting by width changes the sequence and the label bill.}
\centering
\begin{tabular}{lrrr}
\toprule
Panel & Original $\tau_M$ & Witness depth & Increasing-width $\tau_M$\\
\midrule
Churn &365&768&757\\
Credit &19&242&244\\
Rice &26&940&949\\
Shoppers &546&274&996\\
Chess &172&495&465\\
Lexical &470&29&502\\
PISA &480&500&501\\
FiRA &212&500&497\\
\bottomrule
\end{tabular}
\end{table}

\hd{Witnesses and secondary policies.}
For a candidate descent in ranks, we varied hypothetical counts of truth zeros among earlier prediction pairs, keeping all but one count at zero, half rounded down, or the observed number of occurrences of that pair. For each proposed prefix we reconstructed both permissions from exact signs. Failure of this restricted search would have been inconclusive. The witnesses only certify possibility. In the original orders, no $2\to3$ occurred in the first nine sources with any of the seven permutations. FiRA showed it in four of seven, including twice on the primary order.

As a post-hoc diagnostic, choosing the analytic policy for the observed number of widths gave 285.91 seconds on Lexical (13 seeds), 31,771.63 on PISA and 4,155.65 on FiRA (11 seeds). These use predictions only to select a policy. The sharper guarantees do not imply shorter times on those paths.

\hd{Reproduction.}
Our local verification package contains proof checks, source recipes, archived aggregates and a separate audit that starts at the test tables. It verifies the two metrics, 1,512 seed paths, the offline objectives and the reported summaries. The raw trial and annotation files are obtained separately from the providers. The evidence is retrospective on fixed recorded durations, with no claim that reordering trials preserves human behavior.
\section{Duration forecasts on additional panels}\label{app:forecastdata}

\hd{Design.}
Our binary MCC replays used cap three, at least three workers and zero delay. Ordered respected the supplied order. Regrouped could move jobs within a mandatory block. Both retained the original comparator, $13/7$ guarantee and purchased set. We specified this comparison locally before replay, without external preregistration. We added the two text sources after observing the visual panels' label sparsity and coincident predictions, retaining all eight sources.

\hd{Sources and splits.}
For four studies we held out one third of participant IDs by hash, rounded down. Categorical naive Bayes and an inverse-class-weighted depth-two tree predicted response errors. We used item and attempt group for \href{https://cran.r-project.org/web/packages/LNIRT/refman/LNIRT.html\#CredentialForm1}{Credential Form 1}, word, length and class for \href{https://cran.r-project.org/web/packages/languageR/refman/languageR.html\#lexdec}{English nouns}, item and angle for \href{https://cran.r-project.org/web/packages/diffIRT/refman/diffIRT.html\#rotation}{mental rotation}, and item and stage for \href{https://cran.r-project.org/web/packages/hmcdm/refman/hmcdm.html\#L_real_array}{spatial learning}. Every test item also occurred in training under another ID. The held-out noun panel involved just seven people and 15 errors.

On \href{https://huggingface.co/datasets/judgmentbench/JudgmentBench}{JudgmentBench} \citep{fcjudgment}, we matched archived GPT-5.4 and GPT-5.4-mini choices to 1,530 individual attorney votes by assignment and ordered output IDs. We held out 15 of 30 tasks with disjoint outputs. Task category and binned total text length predicted durations, which can include inactivity. We retained five times above one hour.

On \href{https://huggingface.co/datasets/allenai/multipref}{MultiPref} \citep{fcmultipref}, we excluded Anthropic sources to avoid reuse, selected one nonexpert vote per comparison by hash, dropped ties and kept one comparison per deduplicated prompt. We held out a third of prompts and fit both classifiers on length and code-format features. Times cover all annotation criteria. Restriction to known strict votes omits the cost of identifying ties in a live study. Of the test annotators, 44 of 46 on JudgmentBench and 79 of 80 on MultiPref also supplied training data. Forecasts excluded identity.

We selected up to 512 test rows per source by hash, keeping each answer with its duration. We forecast by the training median for each feature tuple, using the global training median for unseen tuples. Of 3,844 test records, 2,951 contributed to Table~\ref{tab:forecastdata}. Predictions coincided on all 512 part-visibility records from CUB \citep{fccub}, a free tie. The 381 VisualProbe sessions in Human Search Traces \citep{fcminio,fcevivit} had relative times only and one positive for multiple final boxes.

\begin{table}[ht]
\centering
\caption{Additional MCC panels, estimated durations, salt 0 and zero delay unless stated. $D$ counts prediction disagreements. $A$ is expected service in seconds for Analytic. Ordered and Regrouped give percentage savings against $A$. The last columns compare Regrouped to Greedy on the main order and by median across six orders. Positive values mean faster service.}\label{tab:forecastdata}
\begin{tabular}{lrrrrrrrr}
\toprule
Panel & $N$ & $D$ & $\tau$ & $A$ (s) & Ordered & Regrouped & vs.\ Greedy & Six orders\\
\midrule
Credential Form 1 &512&194&244&8,606.14&$+0.44$&$+0.60$&$+0.88$&$+0.51$\\
English nouns     &512&143&322&102.21&$-0.35$&$-0.14$&$-0.33$&$-0.34$\\
Mental rotation   &391&38&387&554.61&$0.00$&$+0.13$&$+1.36$&$-0.21$\\
Spatial learning  &512&227&490&10,731.79&$-0.10$&$-0.35$&$-0.93$&$-0.07$\\
JudgmentBench     &512&165&152&19,253.17&$-0.16$&$+0.83$&$+2.40$&$-0.74$\\
MultiPref         &512&66&381&50,886.29&$+0.25$&$+0.27$&$+0.95$&$+0.33$\\
\bottomrule
\end{tabular}
\end{table}

\hd{Controls and sensitivity.}
We sorted local IDs by SHA-256 of \textsf{v12|0|ID}, then stably placed disagreements first. Salts 1--5 reused the rows. We averaged over seeds before computing $100(1-T_{\rm policy}/T_{\rm reference})$ for each panel and order. The median main-order savings against Analytic were $-0.05\%$ for Ordered and $+0.20\%$ for Regrouped. Across the 36 correlated panel--order pairs, Ordered was faster on 11, tied on seven and slower on 18. Regrouped was faster on 17, tied on three and slower on 16. The shifted grid also beat Regrouped on the primary JudgmentBench order (19,015.15 versus 19,093.00 seconds).

With constant estimates, Ordered matched Analytic on all 36 pairs. Sorting the singleton stream by estimated time beat merging it in original order on 24 pairs, tied on four and lost on eight. Supplying actual times in advance raised median main-order savings against Analytic to $1.66\%$ and $3.34\%$. Charging one panel median per request on the original estimated-time plans gave $-0.14\%$ and $-0.03\%$. Using file order at zero delay gave $-0.10\%$ and $-0.41\%$.

\hd{Requests.}
The ordered $13/7$ path bound on JudgmentBench was $366/7$ requests. Greedy used 52. Analytic and Ordered each averaged $367/7$. In spatial learning Analytic met the bound of 164 while Ordered averaged $166.29$ and took longer. Fixed-time replay excludes computation and cannot measure reassignment effects or live throughput.

\hd{Post-hoc forecast check.}
Against the overall training median, the feature-based forecast reduced mean absolute error on four of six full test panels. On spatial learning the error fell by $11.48\%$, yet Regrouped took $0.35\%$ longer than Analytic. Conversely one JudgmentBench feature group had only two training observations, with a median of 9,490 seconds versus 107 seconds on its 18 test records. The overall mean absolute error rose from 246 to 566 seconds on JudgmentBench. Service gains depend on which items share a batch and can diverge from the accuracy of individual estimates.

\hd{Planned controls.}
Against Greedy, Ordered saved a median $0.82\%$ on the six main orders and $-0.59\%$ in file order. Ordered was faster on 17 of 36 correlated disagreement-first orders and slower on 19. Reversing the forecast ranking gave median main-order savings of $0.04\%$ for both Ordered and Regrouped against Analytic. On JudgmentBench, all five recorded times exceeding one hour lie outside the 152 purchased jobs of the primary order.

\hd{A static sort.}
The study also sorted jobs within each prediction pair by decreasing estimate in the initial certified stretch. With Analytic the median main-order saving over the unsorted reference was $0.32\%$, but the worst ratio on the recorded label path against the original comparator reached three on five of six panels. For example, on MultiPref this static policy took 50,562 seconds of expected service, compared with 50,748 for Regrouped. Holding the answers and forecasts fixed and varying actual times gives worst ratios of $3$ and $13/7$, respectively, by the intersection count in Appendix~\ref{app:forecastpolicy}. This post-hoc illustration compares specific policies on the same paid set. The difference is not a minimum price for protection.
\section{What the worst-case bounds predict on archived panels}\label{app:diagnostic}
All analyses in this appendix are post hoc. They use the same six panels as Table~\ref{tab:forecastdata}. No new observations were collected. A panel contributes several dependent orders. We report the full range over orders where relevant and do not treat the orders as independent draws.

\subsection{Solving the full tree on small subproblems}
We took the first twelve jobs of each main order and, separately, of each original file. We recomputed the comparison at $N=12$ from those predictions. Changing the order used for selection can change which twelve rows are included. Within each subproblem both metrics receive the same rows in exactly the same order. The optimal values concern those small tables, not prefixes of scores defined on the larger panels.

\begin{table}[ht]
\centering
\caption{Full-tree checks. Each cell gives the optimal randomized ratio and the ratio of the uniform shifted grid, both in the worst case over all labels and times. The grid always has the same value as the optimum or a larger one. A dagger indicates an MCC comparison tied on every labeling.}
\label{tab:slices}
\begin{tabular}{lcccc}
\toprule
 &\multicolumn{2}{c}{Disagreements first, salt 0}&\multicolumn{2}{c}{File order}\\
\cmidrule(lr){2-3}\cmidrule(lr){4-5}
Panel &MCC & Macro-F1 & MCC & Macro-F1\\
\midrule
Credential Form 1& $7/4,\ 2$&$7/4,\ 2$&$5/3,\ 5/3$&$7/4,\ 2$\\
English nouns& $5/3,\ 5/3^\dagger$&$5/3,\ 5/3$&$5/3,\ 5/3$&$5/3,\ 5/3$\\
Mental rotation& $5/3,\ 5/3^\dagger$&$5/3,\ 5/3$&$5/3,\ 5/3$&$5/3,\ 5/3$\\
Spatial learning& $5/3,\ 5/3^\dagger$&$5/3,\ 5/3$&$5/3,\ 5/3$&$7/4,\ 2$\\
JudgmentBench& $7/4,\ 2$&$7/4,\ 2$&$5/3,\ 5/3$&$5/3,\ 5/3$\\
MultiPref& $5/3,\ 5/3^\dagger$&$5/3,\ 5/3$&$5/3,\ 5/3$&$5/3,\ 5/3$\\
\bottomrule
\end{tabular}
\end{table}

For each subproblem and metric, we computed the sign under all 4,096 assignments. Backward induction determines every decisive prefix and permission. We solved the flow program in Appendix~\ref{app:causal-flow}, reconstructed rational primal and dual solutions and verified feasibility and matching objectives by integer arithmetic for all 24 problems. The grid values use every shift and the formula of Proposition~\ref{prop:grid}. In the four daggered cases the classifiers are constant and opposite. Both MCCs are zero, so the full-read tie convention alone creates the scheduling problem. In the two file-order separations, both predictors vary for Credential Form 1 and one is constant for Spatial learning. Neither MCC comparison ties on every labeling.

\subsection{Where can three slow labels hurt?}
For each of 36 disagreement-first panel--order pairs, let $M$ be the maximum recorded time among the purchased jobs. For every legal triple in turn we replace its three durations by $M$, and separately by $10M$. Other jobs, permissions, labels and zero delay stay fixed. The slowdowns are synthetic, even when bounded by the observed maximum. Policies do not receive $M$. We recompute the legal hindsight optimum on every input and take each policy's largest ratio over all tested locations on that path. The largest ratios can occur at different locations.

\begin{table}[ht]
\centering
\caption{Ratio of expected time to legal hindsight. Entries give the minimum, median and maximum over 36 correlated orders. The first column uses recorded times. Each other column tests 11,439 triples in total.}
\label{tab:stress}
\begin{tabular}{lccc}
\toprule
Policy & Recorded & Worst at $M$ & Worst at $10M$\\
\midrule
Analytic & $1.004,\ 1.044,\ 1.125$ & $1.013,\ 1.068,\ 1.230$ & $1.106,\ 1.212,\ 1.582$\\
Grid & $1.005,\ 1.047,\ 1.109$ & $1.010,\ 1.063,\ 1.211$ & $1.082,\ 1.176,\ 1.636$\\
Greedy & $1.001,\ 1.044,\ 1.152$ & $1.014,\ 1.074,\ 1.274$ & $1.123,\ 1.243,\ 1.682$\\
\bottomrule
\end{tabular}
\end{table}

At both scales the worst grid location on each of the five paths with a transition was unique. It was exactly the triple newly permitted by that transition. At $10M$, Analytic had a smaller maximum than Greedy on all 36 paths. Comparing the \emph{same} perturbed location, Analytic was faster than Greedy on 7,611 of 11,439 inputs, and faster than Grid on 4,321. The larger perturbation extrapolates beyond the recorded range. Membership in the five-path group depends on realized labels and cannot be used to select an algorithm before labeling.

\subsection{Selecting a guarantee before observing any label}

For binary MCC let $w_j$ be the magnitude of a signed contribution in Section~\ref{sec:structure}, half its width. At a candidate prefix of depth $i$, write $S$ for the signed sum so far and $R$ for the remaining sum of magnitudes. With at least three jobs left and $a,b'$ the next two magnitudes, the conditions are
\[
 q_i=2\iff R-2(a+b')<|S|\le R-2a,\qquad
 q_i=3\iff |S|\le R-2(a+b').
\]
To bound the longest possible run from predictions alone, try $k=3,2,1$ in that order. Longer runs are excluded by the four widths. At each starting depth with at least $2k+2$ jobs left, relax the possible initial sums to $[-\sum_{j\le i}w_j,\sum_{j\le i}w_j]$. Intersect with the required open or closed conditions for the next permission in $(2,3)^k$. Translate the surviving intervals by both signs of the next magnitude and repeat. No realizable run can be removed. Take the largest length surviving anywhere, or zero if none. This is an upper bound. It can include unattainable sums. Each candidate run spans at most six permission positions. Thus the number of tests per start is bounded independently of $N$, giving linear time with exact sign comparisons.

We used the second routing rule in Appendix~\ref{app:alt-policy} only if this upper bound gave a strictly smaller guaranteed ratio than the width-specific rule. We retained the latter on ties. Three panels have three widths and use $20/11$ as the reference, three have four widths and use $13/7$. The new bound was $9/5$ on five of six main orders and improved the guarantee on 29 of 36 disagreement-first orders. Across the 36, service was faster on 11, unchanged on seven and slower on 18. The median paired saving was $-0.0015\%$. On the six file orders it improved the guarantee three times. This comparison tests existing upper bounds, without implying they are individually optimal.

\subsection{A consistency bound need not predict a service gain}

We also replayed the threshold policy from Theorem~\ref{th:growth} at zero delay. We partitioned the threshold support at ratios of a forecast running maximum to a subsequent forecast within a possible batch. Each resulting interval has constant decisions, so we averaged its cost with its probability, including the atom at $e/4$. This uses floating-point weights and no sampling of thresholds. On the six main orders the service savings against Analytic had medians $-1.26\%$ for estimated and $-1.00\%$ for exact times. Median request savings were $-4.90\%$ and $-15.30\%$. On the 36 related orders the corresponding service savings were $-1.84\%$ and $-1.17\%$. Even exact times did not give a reliable speedup. The policy proves a separation between worst-case guarantees. The ordered optimization in Appendix~\ref{app:forecastpolicy} targets service on particular inputs.
\section{How the certificate and the order set the label budget}\label{app:labelproof}

A schedule controls when replies arrive. The certificate and the order determine how many replies the evaluator needs. We first isolate the effect of a conservative certificate. We then vary the order on the very same table. Throughout, one label resolves a row for both classifiers.

\subsection{Two classes must use the same completion}

Fix a prefix and a direction $A>B$. Let $d_c(z)$ be half the difference in class-$c$ F1 on completion $z$. On each unread disagreement we may set the truth to $B$'s prediction when minimizing either term or their sum. Switching a hit from $A$ to $B$ weakly decreases both terms, including when a class disappears (Appendix~\ref{app:guards}). Let $\mathcal Z_r$ be the remaining completions with exactly $r$ rows labeled 1, and let $\mathcal Z=\bigcup_r\mathcal Z_r$. Minimize only over nonempty sets. Three lower bounds on the gap satisfy
\[
 \underbrace{\sum_c\min_{z\in\mathcal Z}d_c(z)}_{\text{separate}}
 \ \le\
 \underbrace{\min_r\sum_c\min_{z\in\mathcal Z_r}d_c(z)}_{\text{shared count}}
 \ \le\
 \underbrace{\min_{z\in\mathcal Z}\sum_c d_c(z)}_{\text{joint}} .
\]
The first inequality forces the same class size. The second forces the same labels within that size. A positive bound suffices for a strict win. Test the reverse direction independently. The joint test is exact. A conservative test can require labels beyond $\tau$ and so serves here only as a comparator for acquisition.

For a fixed $r$, the two terms are affine in the number of true ones among the remaining $11$ rows. Its feasible integer endpoints follow by placing as many or as few of the required ones there as possible. The shared-count test may use a different endpoint for each term. The joint test evaluates the sum at each endpoint. This also explains how the exact bounds for a single positive class in \citet{f1} can be used in a two-class comparison.

\subsection{A large worst-case gap with a small average on the same table}

\begin{prop}[Distance between consecutive agreements of one type]\label{prop:occurrence}
For each integer $m\ge307$ there is a table of $2m$ rows with six disagreements. In \emph{every} disagreement-first order the joint test stops at the second $00$ row and the separate test at the third. The maximum number of extra labels is $m+8$. If the agreements are uniformly permuted, the expected extra cost is $(2m-5)/(m-12)$, which tends to two.
\end{prop}

\begin{proof}
Use the following multiplicities. The notation $ab$ denotes a pair of predictions, in model order.
\[
\begin{array}{c|rrrr}
 (ab,\text{truth}) &(10,1)&(10,0)&(00,0)&(11,1)\\ \hline
 \text{rows} &5&1&m-13&m+7
\end{array}
\]
The predicted one counts are $p=m+13$ and $q=m+7$. After the disagreements, the error counts satisfy $E_A=E_B-4$ under every completion. Put $s=q+r-2m$. A classifier with $k$ predicted ones and $E$ errors scores $1-2mE/D_k$ with $D_k=(k+r)(4m-k-r)>0$. Since $D_p-D_q=-12(s+3)$, the gap has the sign of
\[
 G=4(4m^2-s^2)-12(s+3)E_B .
\]

\textit{Joint test.} Just before the second $00$, setting every unread label to one gives $s=m+5$, $E_B=m-9$ and $G=764-28m<0$. This completion respects any earlier $11$ replies. At the second $00$, $B$ has at least three true negatives. Hence $s\le m+4$ and $E_B\le 2m-s-6$. For $s\le-3$, $G>0$ immediately. Otherwise,
\[
 G/4\ \ge\ 4m^2-6ms-18m+2s^2+27s+54\ \ge\ m+194 .
\]
The derivative of the quadratic in $s$ is at most $43-2m<0$ on this interval. The actual winner is therefore $A$, and the earlier contrary completion rules out any earlier strict verdict.

\textit{Separate test.} Let $x$ of the $11$ rows be assigned zero and $y$ of the $00$ rows be assigned one. Observed agreements are correct, so only unread rows can contribute to $x,y$. Direct substitution gives
\[
 d_1=\frac{4m+53+x+5y}{(2m+25-x+y)(2m+19-x+y)},\qquad
 d_0=\frac{4m-53-x-5y}{(2m-25+x-y)(2m-19+x-y)} .
\]
Just before the third $00$, take $(x,y)=(0,0)$ for $d_1$ and $(0,m-15)$ for $d_0$. Both completions are feasible separately, regardless of the observed $11$ rows. Their sum has numerator $-3m^2+879m+12570$ over the product of the two denominators. This is negative at $m=307$ and decreasing thereafter. Thus the separate test cannot yet certify $A$.

At the third $00$, $0\le x\le m+7$ and $0\le y\le m-16$. Write $t=m-16-y$, and let $n_c,D_c'$ be the displayed numerator and positive denominator of $d_c$. Expanding yields
\begin{align*}
 (m+10)n_1-D_1' &=5m+55+y(22+t)+x(5m+54+2y-x)>0,\\
 (m+10)n_0+D_0' &=5m+297+t(7m+38+t)+x(m-22+2t+x)>0.
\end{align*}
Consequently $d_1>1/(m+10)$ and $d_0>-1/(m+10)$ even when evaluated on different completions. The sum of the two minima is positive. Both tests are monotone as observations accumulate.

\textit{Order.} The extra cost is one plus the number of $11$ rows between the second and third $00$. Placing all $m+7$ there attains the maximum. A uniform permutation makes the $m-12$ gaps around the $m-13$ rows of type $00$ exchangeable, including both exterior gaps. The mean cost difference is $1+(m+7)/(m-12)$.
\end{proof}

At $m=307$ the most unfavorable arrangement gives 8 versus 323 labels. Moving one $00$ forward to position 9 gives 8 versus 9. The two absolute priorities of the Magnitude rule in Appendix~\ref{app:ordercost} are 5 and 1 here, so it also attains the one-label gap. The mean gap over random agreement orders on the same table is $609/295$. This construction separates two certificates for a fixed order. Any two exact tests on that order still stop together.
\section{Separating label, request and service costs in replay}\label{app:labeldata}

This post hoc comparison reuses the seven primary panels with differing predictions from Appendix~\ref{app:data} and the six additional timed panels from Appendix~\ref{app:forecastdata}. It excludes exploratory FiRA, identical predictions and the panel with only relative times. We count one test truth per row, shared by both classifiers. The study measures the cost of deciding a winner on a fixed table. It excludes training labels, prior screening and the cost of forming the test set.

\subsection{Keeping the order fixed}

Table~\ref{tab:paid} uses the original disagreement-first orders. Within each group we sort by the SHA-256 hash of the row identifier string as in Appendix~\ref{app:data}, with prefix \textsf{v11} for the original panels and \textsf{v12} for the additional panels, at salt zero. We sum counts over panels before computing percentages. The two metrics are separate tasks. They pick different winners on Lexical, PISA and mental rotation.

\begin{table}[!ht]
\centering
\caption{Labels required for strict decisions in the same order. $D$ counts prediction disagreements. Wait uses the separate test only after all $D$ answers. Separate, Count and Joint use the three bounds in Appendix~\ref{app:labelproof} at every prefix. The last column gives the exact MCC stopping point.}\label{tab:paid}
\begin{tabular*}{\linewidth}{@{\extracolsep{\fill}}lrrrrrrr@{}}
\toprule
&&&\multicolumn{4}{c}{Macro-F1}&MCC\\
\cmidrule(lr){4-7}
Panel & $N$ & $D$ & Wait & Separate & Count & Joint & $\tau_M$\\
\midrule
Churn&787&78&78&59&59&59&365\\
Credit&250&28&28&19&19&19&19\\
Rice&952&26&26&22&22&22&26\\
Shoppers&1,000&23&23&23&23&23&546\\
Chess&512&184&184&145&145&145&172\\
Lexical&512&30&30&29&29&29&470\\
PISA&512&118&308&308&280&280&480\\
\midrule
Credential Form 1&512&194&194&181&181&181&244\\
English nouns&512&143&143&137&137&137&322\\
Mental rotation&391&38&38&32&32&32&387\\
Spatial learning&512&227&417&417&416&416&490\\
JudgmentBench&512&165&165&143&143&143&152\\
MultiPref&512&66&281&281&281&261&381\\
\midrule
Total&7,476&1,320&1,915&1,796&1,767&1,747&4,054\\
\bottomrule
\end{tabular*}
\end{table}

\hd{What each relaxation costs.}
For Wait and Separate we used the paired interval code of \citet{f1} on each class, flipping both predictions and labels for the negative class. Their target is positive-class F1 after all disagreements have been read. Wait is our adaptation to strict macro-F1. Separate also allows an earlier verdict by filling unread disagreements against the proposed winner. That change saves 119 labels. Sharing the class size saves another 29, and sharing the full completion saves 20 more, all on MultiPref. Joint saves $49/1{,}796=2.73\%$ against Separate and $5{,}729/7{,}476=76.63\%$ against reading every row.

\hd{Matched exact comparisons.}
At each candidate number of positive labels, our reference implementation ranks the four prediction pairs by the change in the score gap when a label moves from zero to one. The denominators are fixed, so assigning the required number of ones to the smallest changes minimizes the gap. Empty class terms are set to zero. For MCC we used the additive sign from Section~\ref{sec:structure} with the bounded-loss formulation of \citet{tdc}. For $A$ predicting $P$ zeros, write $z_j=(N\ind\{A_j=0\}-P)/\sqrt{P(N-P)}$, with $z_j=0$ for a constant classifier. Define the analogous weights for $B$. The bounded row loss is $[1-(1-2y_j)z_j/\sqrt N]/2$, separately for each classifier. The mean loss of $B$ minus that of $A$ has the sign of the MCC gap because each weight vector sums to zero.

The labels needed by these two exact procedures coincide with their respective $\tau$ in every case. This equality is required by the model. Scheduling alone saves zero additional labels.

We checked six disagreement-first orders and their six hash-only counterparts per panel, covering 89,868 prefixes including both endpoints of the 156 paths. Repeated orders reuse the same rows. Across the 78 disagreement-first paths, Separate, Count and Joint used 10,910, 10,730 and 10,664 labels. Count matched Joint on 72 paths. The fully shared test can matter substantially in a constructed order even though the median difference here was zero.

\subsection{Changing which rows are purchased}\label{app:ordercost}

Only three of the thirteen main macro-F1 comparisons continued past the last disagreement. In those cases we tested whether the evaluator could save labels by choosing the next agreement type. The Magnitude rule of \citet[Section 3]{f1} prioritizes $00$ and $11$ by decreasing
\[
 \left|\sum_{j\in\mathcal D}(A_j-B_j)y_j\right|
 \quad\text{and}\quad
 \left|\sum_{j\in\mathcal D}(B_j-A_j)(1-y_j)\right|,
\]
respectively, with $\mathcal D$ the disagreement set. We keep hash order on ties. These quantities use only paid answers when the agreement block is reached. The rule was designed for the positive-class sign. We also tried two fixed orders, putting all $00$ or all $11$ first within the agreements. Their identities depend on the class encoding.

\begin{figure}[!ht]
\centering
\setlength{\unitlength}{1pt}
\begin{picture}(446,99)
\put(88,87){\color{black!70}\rule{11pt}{8pt}}
\put(104,87){\small Disagreements}
\put(204,87){\color{query}\rule{11pt}{8pt}}
\put(220,87){\small Both predict 0}
\put(309,87){\color{unread}\rule{11pt}{8pt}}
\put(325,87){\small Both predict 1}
\put(0,61){\small Hash order}
\put(0,36){\small $00$ first}
\put(0,11){\small $11$ first}
\multiput(88,7)(0,25){3}{\color{black!70}\rule{46.2pt}{15pt}}
\multiput(88,7)(0,25){3}{\makebox(46.2,15){\color{white}\small 66}}
\put(134.2,57){\color{query}\rule{46.2pt}{15pt}}
\put(134.2,57){\makebox(46.2,15){\color{white}\small 66}}
\put(180.4,57){\color{unread}\rule{90.3pt}{15pt}}
\put(180.4,57){\makebox(90.3,15){\small 129}}
\put(277,61){\small\textbf{261 labels}}
\put(134.2,32){\color{query}\rule{46.2pt}{15pt}}
\put(134.2,32){\makebox(46.2,15){\color{white}\small 66}}
\put(187,36){\small\textbf{132 labels}}
\put(134.2,7){\color{unread}\rule{216.3pt}{15pt}}
\put(134.2,7){\makebox(216.3,15){\small 309}}
\put(350.5,7){\color{query}\rule{35.7pt}{15pt}}
\put(350.5,7){\makebox(35.7,15){\color{white}\small 51}}
\put(392,11){\small\textbf{426 labels}}
\end{picture}
\caption{Which labels settled macro-F1 on MultiPref? Each bar groups purchases by prediction pair. Hash order interleaves the two agreement types. Prioritizing $00$ keeps the same 66 disagreements and the same 66 purchased $00$ rows while avoiding all 129 purchased $11$ rows. Magnitude chose $00$ first on this panel.}\label{fig:orders}
\end{figure}
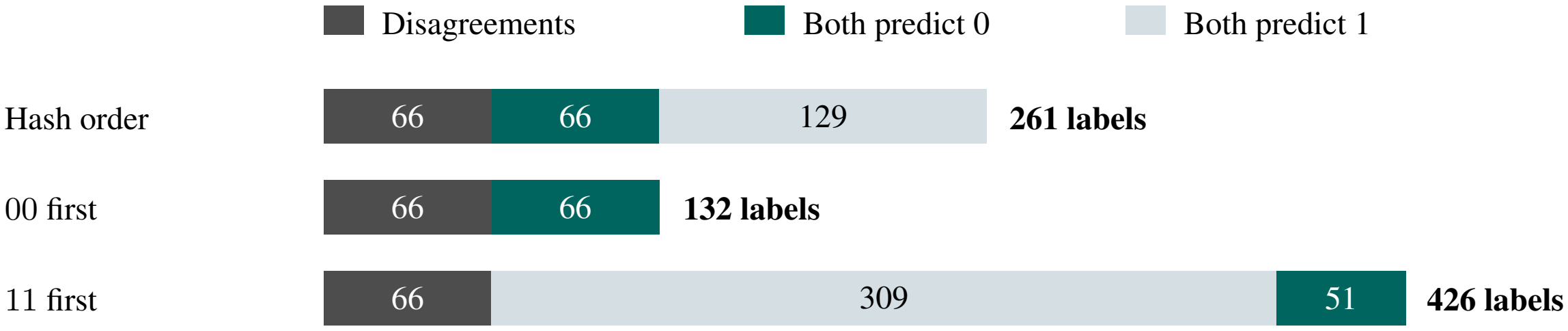

The $00$-first rule used 1,606 labels in total, two fewer than Magnitude. Relative to Magnitude it saved 28 labels on PISA and spent 26 extra on spatial learning. Both rules made the same purchases on MultiPref (Figure~\ref{fig:orders}). Excluding MultiPref leaves a reduction of 10 labels for Magnitude, from 1,486 to 1,476. Across six salts, the $00$-first, Magnitude and $11$-first totals were 9,670, 9,695 and 11,729. We added the fixed orders after inspecting the Magnitude results. On the main order, taking the smaller agreement group first cost 1,657 labels. Alternating the two types until one ran out cost 1,722 or 1,723 depending on which type came first. These comparisons do not establish an advantage for adaptive ordering.

For MCC we tried the opposite of the increasing-width order in Section~\ref{sec:structure}. Taking the largest widths first minimizes the residual interval length after any given number of answers \citep[Eq.~10]{kuboyama}. The residual interval's location still depends on those answers. Nine panels used fewer labels, three tied and Credit required two more. Increasing width, which protects the shifted grid, used 7,250 labels in total. Each order defines its own $\tau$ and hindsight comparison.

\begin{table}[!ht]
\centering
\caption{Changing order with batches of at most three. Labels and requests are totals on 13 panels. Time savings are paired percentages against the corresponding original order, with the median and faster/equal/slower counts on nine timed panels. All rows use zero delay and the main hash salt.}\label{tab:orders}
\begin{tabular*}{\linewidth}{@{\extracolsep{\fill}}llrrrr@{}}
\toprule
Score & Order & Labels & Requests & Median saving & Faster/equal/slower\\
\midrule
Macro-F1 & Original & 1,747 & 591 & --- & ---\\
 & $00$ first & 1,606 & 543 & $0.00\%$ & 2/6/1\\
 & $11$ first & 1,951 & 661 & $0.00\%$ & 0/6/3\\
 & Magnitude & 1,608 & 544 & $0.00\%$ & 1/6/2\\
\midrule
MCC & Original & 4,054 & 1,420 & --- & ---\\
 & Decreasing width & 3,724 & 1,256 & $+2.84\%$ & 7/1/1\\
 & Increasing width & 7,250 & 2,442 & $-8.86\%$ & 2/0/7\\
\bottomrule
\end{tabular*}
\end{table}

\hd{What the timing comparison holds fixed.}
We replayed greedy batches on each static order, preserving the original disagreement-first order within width ties. For Magnitude we end any unfinished disagreement block at its last row, then choose the suffix from its answers. Before this boundary, testing a shorter request depends only on the next predictions and the multiset remaining. At the boundary we rebuild the test on the new order. This adaptive choice lies outside the fixed-order time guarantee. This extra boundary can change batching, even if the preferred order ties. On PISA the original schedule moved from 117 to 120 replies. Magnitude moved from 117 to 118 and then to 121. The same 280 labels and 94 requests took 84.86 more seconds. On MultiPref the replay fell from 87 requests to 44 and from 34,114 to 16,621 seconds. The median service saving for Magnitude was zero (Table~\ref{tab:orders}).

For MCC, the median paired time saving from decreasing width was $2.84\%$ on the main orders. Across 54 dependent timed comparisons it was faster on 35, tied on six and slower on 13, with median savings of $1.30\%$. Reusing recorded times treats each duration as fixed under reassignment. The comparison excludes computation, new annotation and behavioral responses to scheduling.
\section{How to check the results}\label{app:repro}

The commands below document our local verification package. The scripts and data are not distributed with this preprint.

\hd{Mathematical checks.}
From the root of that package, run \textsf{python3 -B verify.py} with assertions enabled. The command checks the file manifest and runs without network access. The proof programs check individual finite witnesses and routing invariants. The coupling, limiting arguments and general bounds are proved in the text.

\hd{New bounds and diagnostics.}
The companion command \textsf{python3 -B additions/verify.py} uses NumPy and SciPy. It checks both run-based policies for $k=0,\ldots,100$, twelve numerical tree programs, the 24 rational primal and dual checks of Table~\ref{tab:slices}, and the threshold policy on 264,384 inputs of length five. With effective times from $\{1,2,3,5,8,13\}$ and all 34 corresponding monotone-endpoint permission words, the largest ratio in this finite test is $145/96$. The code distinguishes the final law from earlier exploratory choices. To rerun the row-level diagnostics in Appendix~\ref{app:diagnostic} from the source panels, use the full forecast command described below.

For the fifteen-row table, \textsf{checks/window\_game.py} starts with the signs of the comparisons on all $2^{15}$ labelings and reconstructs legal requests. It joins schedules on the two specified paths only when all choices made before seeing different replies agree. There are 381,510 compatible pairs. Their minimum total weighted internal cut count is 12, with total weight 14. A separate program, \textsf{checks/independent.py}, enumerates subsets of boundaries and checks the same construction and the other width classes.

\hd{A control that reveals the slow interval.}
The program \textsf{checks/feedback.py} optimizes over the ten tests directly. It knows $L$ and the test family, with one forecast shared by all tests. At each reachable state it chooses a legal length before separating the remaining tests by the labels and durations that the chosen batch returns. Backward induction minimizes the sum of weighted internal cuts. A second pass uses the sum of weighted batch costs divided by each test's own hindsight cost. Randomizing cannot lower these linear objectives.

With $L=10^6$ and $d=0$, the first minimum is 12. The second, divided by 14, is approximately $1.857141$. Replacing all times \emph{before} each tested interval by one lowers the count minimum to 7 and the mean ratio to about $1.500000$. In the control the first nonunit time identifies the interval. The two schedules in the script split disjoint sets of windows. Each can finish a split interval with one further request, giving weighted count 7 on these ten tests alone. In the geometric construction that information may arrive one decision too late. The finite computation illustrates the role of feedback. The bound for arbitrary policies follows from the coupling in Appendix~\ref{app:advice}.

\hd{The four-row example.}
For Proposition~\ref{prop:four}, \textsf{checks/independent.py} checks all six orders of the balanced prediction pairs and every labeling under both metrics. The three distinct patterns of legal partitions give 43,218 exact comparisons over 2,401 shifted duration vectors and six robustness budgets. The program \textsf{checks/envelope.py} enumerates 14 deterministic decision trees, counting choices only at reachable histories. The two mixtures in the proof give affine bounds in $h$. The code checks both endpoints on all 116 path--interval columns and eight designated intervals.

\clearpage
\hd{Label and order comparisons.}
Run \textsf{python3 -B labels/check.py} and \textsf{python3 -B orders/verify.py}. The first checks the two stopping positions from Proposition~\ref{prop:occurrence} for seven sizes and seven orders each. Both scripts check aggregate records and recompute the four bundled UCI panels. The accompanying instructions describe replaying the other nine panels with the original inputs. For MCC we also checked the normalized loss endpoint from the implementation of \citet{tdc} immediately before and at each stopping point. The largest absolute residual over 312 solver calls was below $5\times10^{-17}$. We used exact sign comparisons for decisions. The local package includes the residuals and source references.

\hd{Archived evaluations.}
The two evaluations use different sources and reference policies. Instructions in \textsf{BUILD.md} separate checks of the archived summaries from rebuilding them with the original inputs. The local package omits raw human records. With matching inputs, \textsf{verify.py {-}{-}raw {-}{-}refit} refits the earlier classification models and replays the first evaluation. The separate command \textsf{checks/reproduce.py {-}{-}from} takes the directory of the additional forecast study. It checks the source hashes, reconstructs the panels and runs the policies with the specified orders. A separate accounting checks 1,862 seed paths and 49 request bounds. The archived model choices in JudgmentBench are fixed inputs. Local runtime logs are excluded from equality checks.
\section*{AI assistance}
Codex assisted with mathematical derivations, literature searches, implementation, verification and writing. Claude reviewed an earlier manuscript and separately assessed the run criterion, an earlier forecast bound and the strengthened $7/4$ proof. Those reviews did not cover the new order analysis, the final typeset manuscript or independent reproduction of the experiments.
\end{document}